\documentclass[11pt, a4paper, logo, copyright]{eai}
\usepackage{shlab}

\usepackage[authoryear, sort&compress, round]{natbib}
\usepackage{amsmath,amsfonts,bm}
\usepackage{multirow}
\usepackage{subcaption}
\usepackage{wrapfig}

\def\eqref#1{equation~\ref{#1}}

\def\1{\bm{1}}

\DeclareMathAlphabet{\mathsfit}{\encodingdefault}{\sfdefault}{m}{sl}
\SetMathAlphabet{\mathsfit}{bold}{\encodingdefault}{\sfdefault}{bx}{n}

\usepackage{dblfloatfix}
\usepackage{listings}
\usepackage{url}
\usepackage{graphicx}
\usepackage{amsmath}
\usepackage{mathrsfs}
\usepackage{etoolbox}
\usepackage{cleveref}
\usepackage{tcolorbox}
\usepackage{colortbl}
\usepackage{booktabs}
\usepackage{amsfonts}
\usepackage{nicefrac}
\usepackage{microtype}
\usepackage{caption}
\usepackage{placeins}
\usepackage{multirow}
\usepackage{array}
\usepackage{tabularx}
\usepackage{bm}

\newcommand{\NoCross}{--}
\newcommand{\YesCheck}{\ding{51}}

\newcommand{\pizf}{$\pi_{0.5}$}
\newcommand{\openwam}{OpenWAM}
\newcommand{\internw}{InternW0-$\Delta$}

\title{Beyond Motion Execution: Benchmarking Embodied Agents on Wet-Lab Operations and Procedures}

\correspondingauthor{\fontsize{8}{10}\selectfont\textsuperscript{\textdagger}Corresponding author: Xing Gao (\texttt{gaoxing@pjlab.org.cn}).}

\author[1]{Xing Gao\textsuperscript{*, \textdagger}}
\author[1]{Jiantong Chen\textsuperscript{*}}
\author[1]{Zihou Zhu\textsuperscript{*}}
\author[1,2]{Yude Zou\textsuperscript{*}}
\author[1]{Xinyu Li\textsuperscript{*}}
\author[1]{Yifei Yao}
\author[1]{Shuai Wang}
\author[1]{Zhaoyang Lyu}
\author[1]{Jiafei Cao}
\author[1,2]{Jianming Ma}
\author[1,3]{Guanbo Jiao}
\author[1]{Yukai~Wang}
\author[1,4]{Jian Mao}
\author[1,5]{Kaixu Chen}
\author[1,3]{Xinyu Lian}
\author[1,6]{Shengxin~Zhang}
\author[1]{Dong~Wang}
\author[1]{Dongzhan Zhou}
\author[1,2]{Ning Gao}
\author[1]{Haoxiang Ma}
\author[1]{Ningyu~Yan}
\author[1,7]{Bin~Zhao}
\author[1,2]{Weinan~Zhang}
\author[1,8]{Chunhua~Shen}

\affil[1]{Shanghai Artificial Intelligence Laboratory}
\affil[2]{Shanghai Jiao Tong University}
\affil[3]{Fudan~University}
\affil[4]{Tongji University}
\affil[5]{University~of Science~and~Technology~of~China}
\affil[6]{University of Illinois at Urbana-Champaign}
\affil[7]{Northwestern Polytechnical University}
\affil[8]{Zhejiang~University}

\begin{document}

\begin{abstract}
\links{
  \link{homepage}{Project Page}{https://sage-physicalai.github.io/Wet-OP-Bench-doc/},
  \link{data}{Dataset}{https://huggingface.co/datasets/InternRobotics/WETOP-Bench-Train},
  \link{leaderboard}{Leaderboard}{https://internrobotics.shlab.org.cn/eval/evaluation-list}
}
\vspace{0.5em}

Completing a manipulation sequence does not guarantee wet-lab task success:
an agent may still spill a reagent, miss a target mass, or overshoot a
titration endpoint.
We therefore introduce a 20-task dual-arm simulation benchmark, called WET-OP Bench, which \textit{couples manipulation with evolving experimental states}.
Tasks are organized around laboratory operations composed of shared atomic
manipulation skills, spanning basic operations and experimental procedures
of varying horizons.
Task-specific demonstrations are provided for fourteen tasks, while six are
held out to assess \textit{zero-shot generalization} to new operation
compositions and experimental conditions.
For demonstrated tasks, controlled variations in task configuration,
background, and instruction enable systematic evaluation of within-task
generalization.
The simulator couples manipulation with dynamic liquid transfer,
quantitative instrument feedback, and procedure-conditioned appearance
changes; the same underlying states drive observable feedback and success
checks for containment, quantitative targets, and reaction outcomes.
Reusable interaction graphs implement these state--action couplings across
tasks, while Lab2Sim, an agentic asset-compilation pipeline,
constructs specification-grounded, validated manipulation-ready assets.
Finally, we conduct a capability-oriented evaluation of representative
vision-language-action and world-action models under controlled
within-task and zero-shot settings, combining task
success rates with stage scores and visual-feedback ablations for
partial-progress tracking and failure diagnosis.

\end{abstract}

\maketitle

\section{Introduction}
\label{sec:intro}

Recent advances in embodied intelligence have enabled general-purpose agents to operate in laboratory environments.
Yet wet-lab execution differs from conventional manipulation: success depends not only on object motion, but also on evolving experimental states such as material distribution, instrument readouts, and reaction-dependent appearance.
These states determine both subsequent actions and whether a procedure has been successfully completed.
This raises a central question:
\emph{Can embodied policies and agents execute laboratory operations and procedures under evolving experimental states, and generalize to new compositions and experimental conditions?}

Existing laboratory benchmarks provide important pieces of this evaluation problem, but typically emphasize different subsets of the required capabilities.
AutoBio~\citep{lan2025autobio}, for example, supports precise laboratory-instrument interaction, while its quasi-static liquid model does not model pouring dynamics.
LabUtopia~\citep{li2025labutopia} substantially broadens scientific manipulation with chemical-state changes and hierarchical laboratory tasks; however, its reported tabletop benchmark primarily uses a single arm and does not incorporate liquid dynamics into evaluation.
More recently, Labimus~\citep{wu2026labimus} introduces quantitative precision and stage-level evaluation for chemistry manipulation, but its benchmark centers on solid weighing and a corresponding procedural workflow.
Together, these efforts establish important foundations for evaluating embodied agents in scientific laboratories, yet leave open a broader setting in which \emph{dual-arm coordination, liquid transfer, instrument interaction, quantitative targets, and reaction-dependent feedback jointly determine successful execution}.
Our benchmark targets this setting and further assesses whether demonstrated laboratory operations generalize to new combinations and experimental conditions without task-specific demonstrations.

\begin{figure}[t]
\centering
\includegraphics[width=\textwidth]{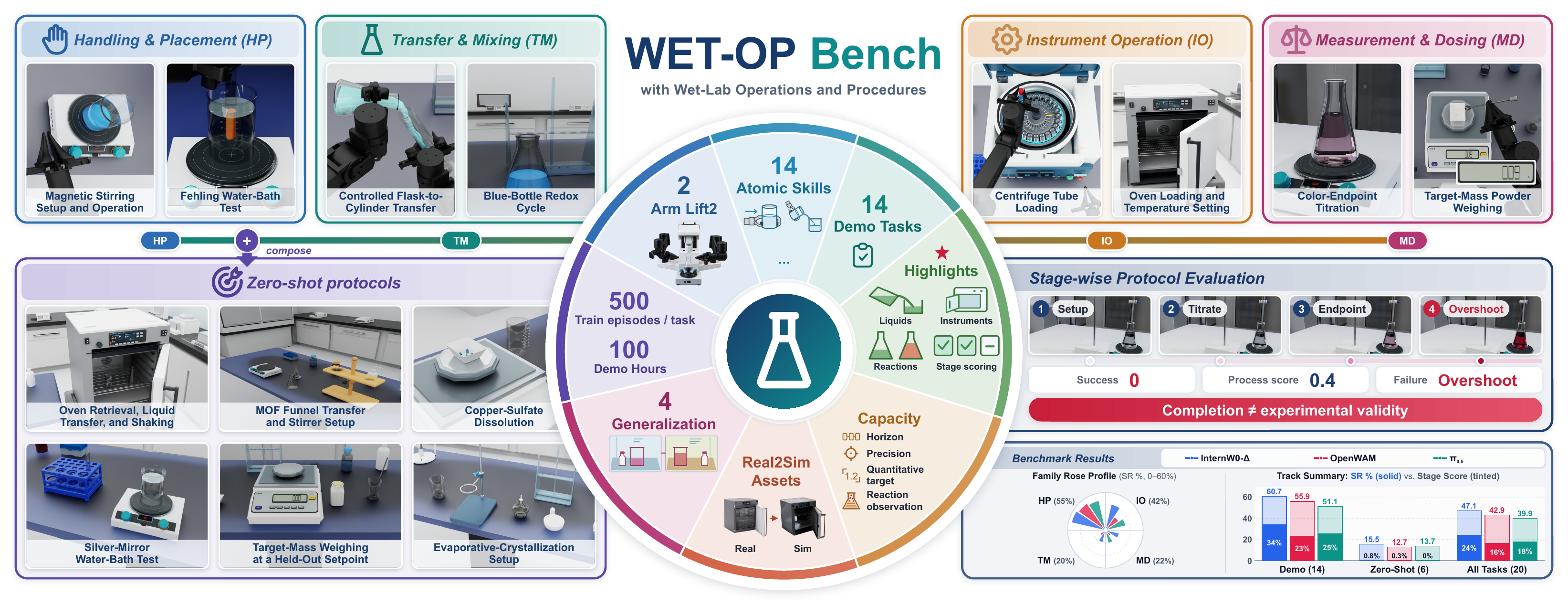}
\caption{Overview of \textbf{WET-OP Bench}. Fourteen demonstrated tasks and six zero-shot protocols span four laboratory-operation families and are annotated by horizon, spatial precision, quantitative-target, and reaction-observation requirements. The benchmark combines controlled within-task variations with cross-task zero-shot evaluation, while stage-wise scoring distinguishes partial procedural progress from experimentally valid completion.}
\label{fig:benchmark}
\end{figure}

To study this problem, we introduce a 20-task dual-arm simulation benchmark, called WET-OP Bench,
in which manipulation is coupled to evolving experimental states.
Rather than treating isolated actions or individual instruments as the unit
of evaluation, we organize tasks around laboratory operations composed of
shared atomic manipulation skills.
The demonstrated tasks span four operation families:
\emph{Handling and Placement (HP)}, \emph{Transfer and Mixing (TM)},
\emph{Instrument Operation (IO)}, and
\emph{Measurement and Dosing (MD)}, with tasks ranging from basic operations
to experimental procedures of varying horizons.
Fourteen tasks provide task-specific demonstrations, while six are held out
without such demonstrations to evaluate zero-shot generalization to new
operation compositions and experimental conditions.
For demonstrated tasks, we further introduce controlled variations in
task configuration, background, and instruction, enabling within-task
generalization to be evaluated separately from transfer to held-out tasks.

To capture the consequences of laboratory actions, the simulator maintains
experimental states that evolve with manipulation, including dynamic liquid
transfer, quantitative instrument feedback, and procedure-conditioned
appearance changes.
These states provide observable feedback during execution, while the same
underlying representations support checks for containment, quantitative
targets, instrument states, and observable reaction outcomes.
Policies must therefore respond to evolving experimental feedback and
determine when task conditions have been satisfied, rather than merely
replaying a prescribed manipulation sequence. We implement this coupling in two layers.
\emph{Lab2Sim}, an agentic asset-compilation pipeline, converts
laboratory-object requests into specification-grounded, validated
manipulation-ready assets.
After asset admission, reusable interaction graphs couple robot--object
interactions to evolving experimental states and their observable outcomes.
This separation allows physical assets and experimental interactions to be
reused across tasks while keeping the states observed by the agent
consistent with those used for evaluation.

We further design the benchmark to characterize how an agent succeeds or
fails rather than reducing every trial to a single endpoint metric.
Tasks are annotated along four execution dimensions:
task horizon, manipulation precision, quantitative-target requirement,
and reaction-observation requirement.
Horizon reflects the number of atomic-skill steps required for execution,
while precision reflects the spatial accuracy demanded by the task;
quantitative-target and reaction-observation requirements capture
state-dependent experimental demands beyond manipulation alone.
For each task, binary task success is complemented by stage
scores that expose partial progress and localize failures within the
procedure.
We use this framework to evaluate representative vision-language-action
and world-action models under controlled
within-task variations and zero-shot held-out tasks.
Together, task-level success and stage-wise diagnostics reveal where
execution breaks down, which experimental requirements remain unmet, and
whether capabilities acquired on demonstrated tasks transfer to new
procedural and experimental contexts.

In summary, our contributions are threefold:
\begin{itemize}
    \item \textbf{Operation-centric wet-lab benchmarking.}
    We introduce a 20-task dual-arm benchmark organized around laboratory operations, with atomic manipulation skills composed into basic laboratory operations and experimental procedures of varying horizons. The benchmark evaluates within-task generalization under controlled variations and cross-task zero-shot generalization to new operation compositions and experimental conditions.
    \item \textbf{Interactive simulation of evolving experimental states.}
    We couple dual-arm manipulation with dynamic liquid transfer, quantitative instrument feedback, and procedure-conditioned appearance changes. Lab2Sim compiles specification-grounded, validated manipulation-ready assets, while reusable interaction graphs couple these assets to task-relevant state transitions. The same evolving states drive both policy-visible feedback and state-dependent evaluation of containment, quantitative targets, instrument states, and observable reaction outcomes.
    \item \textbf{Capability profiling and failure diagnosis.}
    We characterize wet-lab execution along task horizon, manipulation precision, quantitative-target requirements, and reaction-observation requirements. Using task success rates, stage scores, and visual-feedback ablations, we evaluate representative VLA and world-action models under controlled within-task variations and zero-shot held-out tasks, enabling both capability-level comparison and localized failure analysis.
\end{itemize}

\section{Related Work}
\label{sec:related}

\paragraph{General manipulation benchmarks.}
Broad manipulation suites such as GenManip~\citep{gao2025genmanip}, RoboTwin~2.0~\citep{chen2025robotwin2}, and RoboCasa365~\citep{nasiriany2026robocasa365} scale tabletop and mobile-bimanual evaluation across diverse objects, visual layouts, and language instructions.
In those suites, completion mainly depends on final object geometry---target poses, container bounds, or joint angles---so reaching the right end configuration completes an episode.
WET-OP Bench adopts controlled variation splits~\citep{gao2025genmanip} but grades episodes on the resulting experimental state: even a clean pick-and-pour or scooping motion fails if liquid spills past tolerance, a tared balance reading misses the target gram window, or an indicator endpoint is missed or overshot.

\paragraph{Embodied laboratory benchmarks.}
Recent embodied laboratory benchmarks have broadened scientific manipulation, yet key wet-lab capabilities are still evaluated only in part.
AutoBio~\citep{lan2025autobio} supports dual-arm instrument manipulation but excludes pouring dynamics, while LabUtopia~\citep{li2025labutopia} spans hierarchical laboratory tasks and supports fluids and chemical transformations, yet its reported tabletop benchmark remains single-arm and does not incorporate liquid dynamics into evaluation.
Our benchmark brings bimanual coordination, liquid transfer, instrument interaction, and quantitative and containment requirements into a unified evaluation setting.

Generalization and progress evaluation remain similarly fragmented.
LabUtopia emphasizes object- and scene-level variations, while AtomBridge~\citep{pang2026atombridge} addresses state mismatches across skill transitions for long-horizon execution.
We further reserve tasks without task-specific demonstrations to evaluate \textbf{zero-shot generalization to new combinations of operations and experimental conditions}.
Chemistry3D~\citep{li2024chemistry3d} and MATTERIX~\citep{darvish2026matterix} model reaction processes, while Labimus~\citep{wu2026labimus} incorporates quantitative precision and stage-level evaluation for solid weighing. Our benchmark extends this style of evaluation  using spill limits, numerical targets, and observable reaction outcomes as task-specific success criteria.

\section{Benchmark Design}
\label{sec:benchmark}

\begin{table}[t]
\caption{Overview of the WET-OP Bench (indexed \texttt{01}--\texttt{20}).
\textbf{Scope}: \textsc{Op.}, basic operation; \textsc{Proc.}, procedure; \textbf{Hor.}: horizon~(\textsc{S}/\textsc{M}/\textsc{L}: short/medium/long); \textbf{Prec.}: precision~(\textsc{L}/\textsc{M}/\textsc{H}: low/medium/high);
\textbf{Q/R}: quantitative target/reaction observation.
\textbf{Distinctive skills} lists representative atomic skills.}
\label{tab:procedures}
\centering
\footnotesize
\setlength{\tabcolsep}{2.2pt}
\renewcommand{\arraystretch}{1.05}
\begin{tabularx}{\textwidth}{
@{}
>{\centering\arraybackslash}p{0.024\textwidth}
c
>{\centering\arraybackslash}p{0.142\textwidth}
>{\raggedright\arraybackslash}p{0.378\textwidth}
c c c c c
>{\raggedright\arraybackslash}X
@{}
}
\toprule
& \textbf{\#} & \textbf{Family} & \textbf{Task} & \textbf{Scope} & \textbf{Hor.} & \textbf{Prec.} & \textbf{Q} & \textbf{R} & \textbf{Distinctive skills} \\
\midrule
\multirow[c]{14}{=}{\centering\rotatebox[origin=c]{90}{\textbf{Demonstrated Tasks}}}
& 01 & \multirow[c]{3}{=}{\centering\textbf{Handling \& Placement (HP)}}
& Magnetic Stirring Setup and Operation & \textsc{Op.} & M & M & \NoCross & \NoCross & align, place \\
& 02 & & Bimanual Stopper Removal & \textsc{Op.} & S & L & \NoCross & \NoCross & grasp, pick, place \\
& 03 & & Fehling Water-Bath Test & \textsc{Proc.} & M & H & \NoCross & \YesCheck & place, insert \\
\cmidrule(l{3pt}r{2pt}){2-10}
& 04 & \multirow[c]{4}{=}{\centering\textbf{Transfer \& Mixing (TM)}}
& Controlled Flask-to-Cylinder Transfer & \textsc{Op.} & M & M & \NoCross & \NoCross & pour, align, place \\
& 05 & & Liquid Transfer and Stirring & \textsc{Op.} & M & L & \NoCross & \NoCross & pour, stir, place \\
& 06 & & Funnel-Assisted Liquid Transfer & \textsc{Op.} & M & M & \NoCross & \NoCross & insert, pour, align \\
& 07 & & Blue-Bottle Redox Cycle & \textsc{Proc.} & L & M & \NoCross & \YesCheck & pour, insert, shake \\
\cmidrule(l{3pt}r{2pt}){2-10}
& 08 & \multirow[c]{4}{=}{\centering\textbf{Instrument Operation (IO)}}
& Centrifuge Tube Unloading & \textsc{Op.} & M & H & \NoCross & \NoCross & press, pick, insert \\
& 09 & & Centrifuge Tube Loading & \textsc{Op.} & M & H & \NoCross & \NoCross & press, insert \\
& 10 & & Oven Loading and Temperature Setting & \textsc{Op.} & L & H & \NoCross & \NoCross & handover, push, turn \\
& 11 & & Oven Unloading & \textsc{Op.} & M & M & \NoCross & \NoCross & pull, handover, push \\
\cmidrule(l{3pt}r{2pt}){2-10}
& 12 & \multirow[c]{3}{=}{\centering\textbf{Measurement \& Dosing (MD)}}
& Whole-Sample Solid Weighing & \textsc{Op.} & L & M & \NoCross & \NoCross & press, pour, align \\
& 13 & & Color-Endpoint Titration & \textsc{Proc.} & S & M & \NoCross & \YesCheck & turn \\
& 14 & & Target-Mass Powder Weighing & \textsc{Op.} & L & M & \YesCheck & \NoCross & scoop, pour, press \\
\midrule
\multirow[c]{6}{=}{\centering\rotatebox[origin=c]{90}{\textbf{Zero-Shot}}}
& 15 & \textbf{IO+TM} & Oven Retrieval, Liquid Transfer, and Shaking & \textsc{Proc.} & L & M & \NoCross & \NoCross & pull, pour, shake \\
\cmidrule(l{3pt}r{2pt}){2-10}
& 16 & \multirow[c]{2}{*}{\textbf{HP+TM}} & MOF Funnel Transfer and Stirrer Setup & \textsc{Proc.} & L & M & \NoCross & \NoCross & insert, pour, align \\
& 17 & & Evaporative-Crystallization Setup & \textsc{Proc.} & L & M & \NoCross & \NoCross & place, pour, align \\
\cmidrule(l{3pt}r{2pt}){2-10}
& 18 & \textbf{TM} & Copper-Sulfate Dissolution & \textsc{Proc.} & L & M & \NoCross & \YesCheck & pour, stir \\
\cmidrule(l{3pt}r{2pt}){2-10}
& 19 & \textbf{HP} & Silver-Mirror Water-Bath Test & \textsc{Proc.} & M & H & \NoCross & \YesCheck & place, insert \\
\cmidrule(l{3pt}r{2pt}){2-10}
& 20 & \textbf{MD} & Target-Mass Weighing at a Held-Out Setpoint & \textsc{Op.} & L & M & \YesCheck & \NoCross & scoop, pour, press \\
\bottomrule
\end{tabularx}
\end{table}

We formulate wet-lab manipulation evaluation around laboratory operations
and their composition into experimental procedures.
The benchmark contains 20 dual-arm tasks, each paired with task-specific
success criteria and stage annotations, as demonstrated in Figure~\ref{fig:benchmark}.
The evaluation suite is designed to evaluate not only whether an agent completes
a manipulation sequence, but whether the resulting experimental state
satisfies the intended laboratory objective.

\subsection{Task Organization: From Operations to Procedures}
\label{sec:task_organization}

We structure the benchmark around laboratory operations rather than
isolated motion primitives or individual pieces of equipment.
Tasks are built from 14 shared atomic manipulation skills (\emph{grasp, pick, place, pour, stir, press, pull, push, insert, turn, handover, align, shake,} and \emph{scoop}), which are composed
into semantically meaningful laboratory operations and, when required,
into broader experimental procedures.
The benchmark therefore uses operations, rather than individual skills,
as its primary unit of task organization.

At the operation level, we distinguish four families according to the
dominant laboratory operation required for task completion:
\emph{Handling and Placement (HP)},
\emph{Transfer and Mixing (TM)},
\emph{Instrument Operation (IO)}, and
\emph{Measurement and Dosing (MD)}.
HP covers manipulation whose primary objective is to position, place,
remove, or otherwise arrange laboratory objects in task-relevant
configurations.
TM covers controlled material transfer and mixing, including pouring,
funnel-assisted transfer, stirring, and shaking.
IO captures direct manipulation of the mechanical or control state of
laboratory equipment, such as centrifuge and oven operation.
MD covers manipulation coupled to measurement or controlled dosing,
including weighing, target-mass dosing, and endpoint-controlled
titration.

The families are not mutually exclusive at the task level.
A task may compose operations from multiple families when its laboratory
objective requires them in sequence.
For example, retrieving a vessel from an oven and subsequently
transferring and mixing liquids combines IO and TM, whereas funnel-based
transfer followed by apparatus placement combines HP and TM.
Such multi-family labels describe operation composition rather than a
separate task category.

Orthogonal to operation family, we annotate each task by its
\emph{scope}.
A \emph{basic operation} (\textsc{Op.}) is organized around a single
laboratory-operation objective, even when completing it requires multiple
atomic skills or a relatively long action sequence.
An \emph{experimental procedure} (\textsc{Proc.}) requires a broader
sequence of operation-level steps or execution conditioned on an evolving
experimental state.
This distinction is semantic rather than trajectory-based:
oven loading and temperature setting is a long-horizon basic operation,
whereas color-endpoint titration is a short-horizon procedure because
successful termination depends on the evolving state of the solution.

Together, operation family and task scope provide two complementary views
of task structure: family specifies \emph{what kind of laboratory
operation} is performed, while scope specifies \emph{how that operation
participates in the experimental objective}.
Table~\ref{tab:procedures} summarizes the 20 tasks using these annotations,
together with their capability attributes and distinctive atomic skills.
The listed skills are representative rather than exhaustive, highlighting
the manipulation primitives that most distinguish each task.

\subsection{Demonstration and Generalization Protocol}
\label{sec:generalization_protocol}

\begin{table}[t]
\caption{Data splits and generalization protocol.
\textbf{C/B/I} denote task-configuration, background, and instruction variations.}
\label{tab:data_protocol}
\centering
\small
\setlength{\tabcolsep}{8pt}
\renewcommand{\arraystretch}{1.12}
\begin{tabularx}{0.92\textwidth}{@{}l l l c X@{}}
\toprule
\textbf{Split} & \textbf{Data} & \textbf{Setting} & \textbf{Eps./task} & \textbf{Protocol / target} \\
\midrule
\multirow{2}{*}{\textbf{Demo (14)}}
& Train & Joint C+B+I & 500 & 50C--10B--20I verified rollouts \\
\cmidrule(l){2-5}
& Test & C / B / I / Mixed & $4{\times}10$ & Within-task generalization \\
\midrule
\textbf{Zero-shot (6)}
& Test & Mixed & 20 & Cross-task transfer (no demos) \\
\bottomrule
\end{tabularx}
\end{table}

We organize evaluation into two task-level regimes based on the availability
of task-specific demonstrations.
The 14 \emph{demonstrated tasks} provide training demonstrations and
held-out test episodes of the same tasks, while the six \emph{zero-shot
tasks} provide no task-specific demonstrations and are used exclusively
for cross-task evaluation.
Table~\ref{tab:data_protocol} summarizes the resulting data splits and
evaluation settings. Our evaluation protocol builds on the evaluation
framework of GenManip~\citep{gao2025genmanip}, while adapting it to the
requirements of wet-lab manipulation on a fixed-base dual-arm ARX Lift2 (14-DoF) platform.

For each demonstrated task, we construct 500 training episodes with
controlled variation along three dimensions:
\emph{task configuration (C)}, \emph{background (B)}, and
\emph{instruction (I)}.
Task-configuration variations modify task-relevant physical or experimental
parameters, including object positions, liquid amount or color when
applicable, and duration for time-dependent tasks.
Background variations modify task-irrelevant visual context, including
tabletop appearance, room background, and illumination.
Instruction variations change the level of descriptive detail while
preserving task semantics.

To evaluate \emph{within-task generalization}, demonstrated tasks are tested under three isolated shifts---C-only, B-only, and I-only---and a
\emph{Mixed} setting in which all three dimensions vary jointly.
Each setting contains 10 episodes per task, for a total of 40 test episodes.
The task identity, objective, and underlying operation structure remain
unchanged, allowing these settings to isolate robustness to controlled
physical, visual, and linguistic variation.

The six zero-shot tasks are evaluated without task-specific demonstrations.
Each task is tested on 20 episodes under the Mixed setting.
Unlike within-task evaluation, these tasks introduce previously unseen
operation compositions and/or experimental conditions while reusing
operation families and atomic skills represented in the demonstrated set.
This protocol therefore evaluates whether learned laboratory capabilities
transfer beyond the tasks for which demonstrations are provided.

\subsection{Capability Dimensions}
\label{sec:capability_dimensions}

Beyond operation family and procedural scope, we annotate each task along
four execution dimensions: \emph{horizon}, \emph{precision},
\emph{quantitative-target requirement}, and
\emph{reaction-observation requirement}.
Horizon and precision are discretized into three levels,
while the latter two are binary attributes, as presented in Table~\ref{tab:procedures}.

\paragraph{Horizon and precision.}
\emph{Horizon} is determined by the number of atomic-skill steps required
to complete a task, with tasks grouped into short ($\le 5$ steps), medium ($6$--$10$ steps), and long ($>10$ steps)
execution horizons.
\emph{Precision} reflects the spatial accuracy required for successful
manipulation, with tasks grouped into low ($>2\,\mathrm{cm}$), medium ($0.5$--$2\,\mathrm{cm}$), and high ($\le 0.5\,\mathrm{cm}$) precision
levels according to their tightest tolerance to positioning and alignment errors.
These two dimensions characterize complementary aspects of execution
difficulty: sequence length and spatial accuracy.

\paragraph{State-dependent requirements.}
A task is marked \emph{Q} when successful completion requires reaching a
specified quantitative target.
A task is marked \emph{R} when successful completion requires observing a
reaction-induced visual state, such as a titration endpoint, precipitate
formation, or color change.
These annotations capture experimental requirements that depend on
evolving task states rather than motion execution alone and provide descriptive task groupings for profiling model strengths across execution regimes.

\subsection{Success Criteria and Stage-Wise Evaluation}
\label{sec:evaluation}

\begin{figure}[t]
\centering
\includegraphics[width=\textwidth]{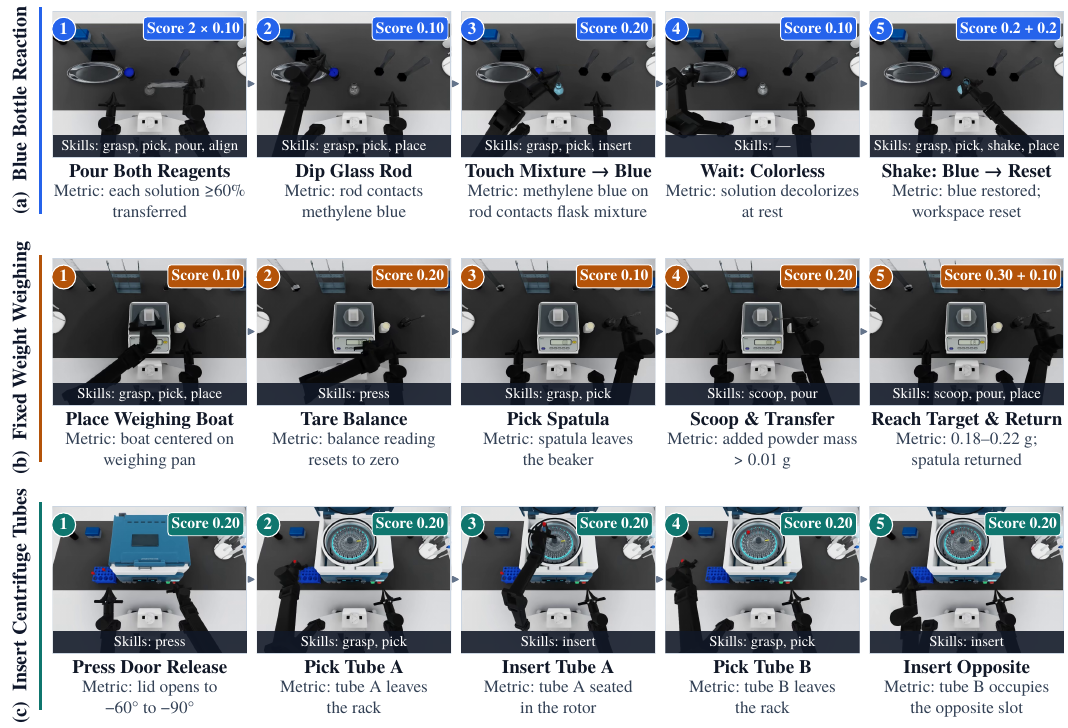}
\caption{Representative workflows and rubric-aligned milestones for three
simulated scientific manipulation tasks.
Each row shows temporally ordered key frames from episode 130 in the
overlook view.
Score badges indicate rubric weights, and the bottom bars list the
associated atomic skills. }
\label{fig:workflows}
\end{figure}

We evaluate each episode at two complementary levels: \emph{task success}
and \emph{stage-wise progress}.
Task success is a binary outcome defined by task-specific terminal
conditions rather than by completion of a prescribed motion sequence.
These conditions are grounded in the resulting experimental state and may
include successful material transfer and containment, instrument
configuration, satisfaction of a quantitative target, or attainment of an
observable reaction outcome.
Consequently, executing the expected manipulation sequence is insufficient
when the resulting experimental state does not satisfy the task objective.

To expose partial progress, each task is further decomposed into sequentially unlocked stages $S_1,\dots,S_K$ with predicate weights summing to $1$ (reported on $0$--$100$). Stage $S_{k+1}$ unlocks once $S_k$ holds; stage score sums satisfied weights across reached stages, whereas binary success ($\mathrm{SR}\in\{0,1\}$) requires all stages through $S_K$---including containment, reaction completion, rotor symmetry, and upright reset---to hold, with all scored requirements stated explicitly in task instructions.
Figure~\ref{fig:workflows} illustrates these milestones and their rubric
weights for three tasks; the full rubrics of all 20 tasks are given in
Appendix~\ref{app:tasks}.

Task success and stage-wise scores therefore serve complementary roles.
The former measures whether the complete laboratory objective is achieved,
whereas the latter localizes where execution breaks down and which
requirements remain unsatisfied.
Because both intermediate and terminal checks are derived from the same
simulated task states that generate observable feedback, the evaluation
captures the consequences of manipulation rather than motion execution
alone.

\section{Interactive Wet-Lab Simulation}
\label{sec:simulation}

\begin{figure}[t]
\centering
\includegraphics[width=\textwidth]{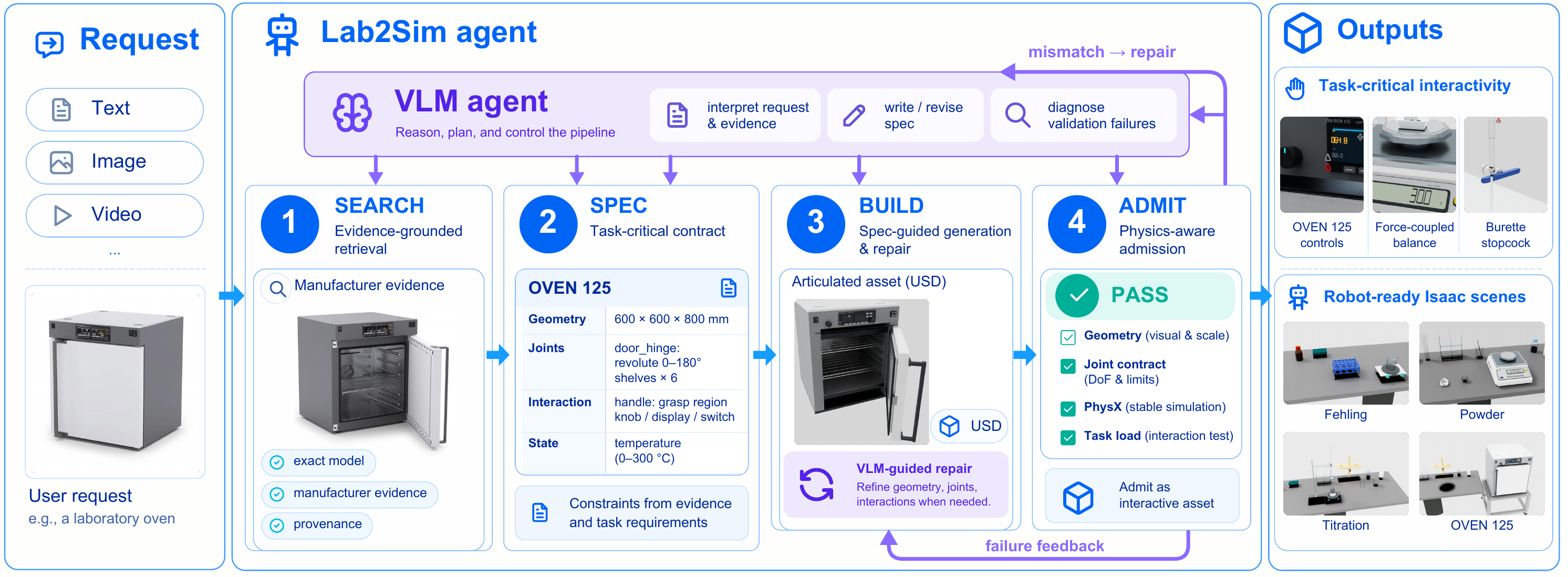}
\caption{\textbf{Lab2Sim request-to-admission pipeline.}
A multimodal asset request is grounded in retrieved evidence, converted
into a task-critical specification, instantiated as an articulated USD
candidate, and admitted only after geometry, articulation, physics, and
interaction validation.
Validation mismatches are fed back to generation for specification-preserving repair.
The admitted assets provide robot-ready scene components; evolving
experimental behaviors are attached subsequently through reusable
interaction graphs.}
\label{fig:scene-pipeline}
\end{figure}

The benchmark requires both robot-operable laboratory assets and
experimental states that evolve with manipulation.
We implement these requirements in two layers: Lab2Sim constructs and
validates robot-ready assets, while reusable interaction graphs augment
the admitted assets with task-relevant experimental dynamics.

\subsection{Lab2Sim: From Requests to Robot-Ready Assets}
\label{sec:lab2sim}

Lab2Sim is an agentic asset-compilation pipeline that converts laboratory
object requests into validated, manipulation-ready USD assets.
As illustrated in Figure~\ref{fig:scene-pipeline}, a request progresses through
evidence retrieval, task-critical specification, asset generation (optionally invoking image-to-3D geometry frontends; \citealp{hunyuan3d2025hunyuan3d}), and
physics-aware admission.
The retrieved evidence is first distilled into a specification that
defines the geometry, articulation, and interaction interfaces required
for robotic execution.
This specification serves as a persistent contract for subsequent
generation and repair: validation failures may trigger revision of the
asset candidate, but not silent relaxation of the task-critical
constraints.

A generated candidate is admitted only after runtime and interaction
checks, with a designed ConvertAsset used for the underlying
asset conversion and physics qualification.
Failed candidates are returned to the generation stage with the detected
mismatch, forming a specification-preserving repair loop.
The output of Lab2Sim is therefore a robot-ready asset with validated
geometry and articulation, rather than merely a visually plausible USD.
Lab2Sim stops at asset admission; time-varying processes such as liquid
transfer, reaction-dependent appearance, and quantitative readouts are
introduced by the interaction layer below.

\subsection{Reusable Interactions for Evolving Experimental States}
\label{sec:evolving_states}

Robot-ready assets alone do not capture the evolving experimental states
required by wet-lab execution.
We therefore bind reusable OmniGraph interaction graphs to admitted assets,
coupling task-relevant robot--object interactions to state transitions in
the scene.
The graphs are reused across tasks rather than implemented as
task-specific callbacks, and support three classes of benchmark
interactions.
First, liquid transfer and containment simulate PhysX position-based dynamics fluid particles inside vessel colliders coupled to articulated flow controls such as burette stopcocks.
Second, procedure-conditioned appearance changes update material states in response to mixing, immersion with per-episode sampled latency, stopcock closure, or shaking.
Third, quantitative instrument feedback tracks analytical-balance pan mass with a button-triggered tare offset $m_0$ rendered directly onto the in-scene digital display.

The same graph-maintained states drive both policy-visible feedback and
task evaluation.
Liquid states determine visible transfer and spill outcomes, reaction
states determine appearance changes such as color, precipitate, or surface
formation, and instrument states determine numerical feedback such as
balance readings observed purely through RGB cameras without privileged state access.
This shared state representation keeps observation and evaluation
consistent, so task success reflects the experimental consequences of
manipulation rather than motion completion alone.

\section{Experiments}
\label{sec:experiments}

\subsection{Experimental Setup}
\label{sec:exp_setup}

We evaluate three fine-tuned end-to-end policies: a VLA (\pizf{}; \citealp{intelligence2025pi05}) and two world-action models (\openwam{}; \citealp{wang2026openwam}, and \internw{}; \citealp{miao2026internw0delta}).
All three models are fine-tuned on the 14 demonstrated tasks for 100k steps with a batch size of 256, without color or photometric jitter so that subtle reaction-color cues remain intact.
We report task success rate (SR) and $0$--$100$ stage score over three independent evaluation runs, macro-averaged across the 14 demonstrated tasks, the 6 zero-shot tasks, and all 20 tasks combined.

\subsection{Main Results and Stage Diagnostics}
\label{sec:main_results}

\begin{table}[t]
\caption{Benchmark evaluation across demonstrated operation families, held-out zero-shot tasks, and all 20 tasks: success rate (SR, \%) and stage score (0--100). }
\label{tab:main_results}
\centering
\footnotesize
\setlength{\tabcolsep}{0pt}
\setlength{\aboverulesep}{1.2pt}
\setlength{\belowrulesep}{1.2pt}
\renewcommand{\arraystretch}{1.08}
\begin{tabular*}{\textwidth}{@{\extracolsep{\fill}}l cc cc cc cc cc cc cc@{}}
\toprule
& \multicolumn{10}{c}{\textbf{Demonstrated Tasks (14 tasks, all settings)}} & \multicolumn{2}{c}{\textbf{Zero-Shot (6)}} & \multicolumn{2}{c}{\textbf{All Tasks (20)}} \\
\cmidrule(lr){2-11}\cmidrule(lr){12-13}\cmidrule(l){14-15}
& \multicolumn{2}{c}{HP (3)} & \multicolumn{2}{c}{TM (4)} & \multicolumn{2}{c}{IO (4)} & \multicolumn{2}{c}{MD (3)} & \multicolumn{2}{c}{\textbf{Demo All (14)}} & \multicolumn{2}{c}{\textbf{ZS All (6)}} & \multicolumn{2}{c}{\textbf{Overall (20)}} \\
\cmidrule(lr){2-3}\cmidrule(lr){4-5}\cmidrule(lr){6-7}\cmidrule(lr){8-9}\cmidrule(lr){10-11}\cmidrule(lr){12-13}\cmidrule(l){14-15}
\textbf{Model} & SR & Score & SR & Score & SR & Score & SR & Score & SR & Score & SR & Score & SR & Score \\
\midrule
\pizf{} & 48.1 & \textbf{67.4} & 3.8 & 23.1 & 32.9 & 75.5 & 20.8 & \textbf{39.7} & 25.2 & 51.1 & 0.0 & 13.7 & 17.7 & 39.9 \\
\openwam{} & 51.7 & 65.7 & 10.0 & 45.4 & 25.4 & 76.1 & 10.3 & 33.3 & 23.4 & 55.9 & 0.3 & 12.7 & 16.5 & 42.9 \\
\internw{} & \textbf{55.0} & 65.7 & \textbf{19.6} & \textbf{51.4} & \textbf{42.1} & \textbf{83.5} & \textbf{22.2} & 37.6 & \textbf{34.2} & \textbf{60.7} & \textbf{0.8} & \textbf{15.5} & \textbf{24.2} & \textbf{47.1} \\
\bottomrule
\end{tabular*}
\vspace{0.1in}
\caption{Cumulative stage pass rates  ($S_1$--$S_5$, \%)  across all settings on representative state-coupled tasks.}
\label{tab:stages}
\centering
\footnotesize
\setlength{\tabcolsep}{0pt}
\setlength{\aboverulesep}{1.2pt}
\setlength{\belowrulesep}{1.2pt}
\renewcommand{\arraystretch}{1.05}
\begin{tabular*}{\textwidth}{@{\extracolsep{\fill}}l l ccccc@{}}
\toprule
\textbf{Task (Stage semantics)} & \textbf{Model} & \textbf{S1} & \textbf{S2} & \textbf{S3} & \textbf{S4} & \textbf{S5} \\
\midrule
\multirow{3}{*}{\shortstack[l]{\#14 Target-Mass Weighing ($0.20{\pm}0.02\,\mathrm{g}$)\\{\scriptsize Boat on pan / Tare / Pick spoon / Add $>0\,\mathrm{g}$ / In $0.20{\pm}0.02\,\mathrm{g}$}}} & \internw{} & 35.0 & 35.0 & 30.8 & 15.8 & 1.7 \\
 & \openwam{} & 75.8 & 75.8 & 68.3 & 30.0 & 0.8 \\
 & \pizf{} & 75.8 & 72.5 & 67.5 & 0.8 & 0.0 \\
\midrule
\multirow{3}{*}{\shortstack[l]{\#20 Zero-Shot Weighing ($0.12{\pm}0.02\,\mathrm{g}$)\\{\scriptsize Boat on pan / Tare / Pick spoon / Add $>0\,\mathrm{g}$ / In $0.12{\pm}0.02\,\mathrm{g}$}}} & \internw{} & 41.7 & 41.7 & 41.7 & 33.3 & 5.0 \\
 & \openwam{} & 83.3 & 83.3 & 78.3 & 40.0 & 1.7 \\
 & \pizf{} & 85.0 & 85.0 & 85.0 & 8.3 & 0.0 \\
\midrule
\multirow{3}{*}{\shortstack[l]{\#08 Centrifuge Tube Unloading\\{\scriptsize Open lid / Pick \& insert both tubes into rack (-- for S3--S5)}}} & \internw{} & 100.0 & 30.8 & -- & -- & -- \\
 & \openwam{} & 100.0 & 6.7 & -- & -- & -- \\
 & \pizf{} & 100.0 & 10.8 & -- & -- & -- \\
\midrule
\multirow{3}{*}{\shortstack[l]{\#13 Color-Endpoint Titration\\{\scriptsize Turn open \& dispense / Pink endpoint \& stopcock closed (-- for S3--S5)}}} & \internw{} & 96.7 & 30.0 & -- & -- & -- \\
 & \openwam{} & 95.0 & 1.7 & -- & -- & -- \\
 & \pizf{} & 95.0 & 28.3 & -- & -- & -- \\
\bottomrule
\end{tabular*}
\end{table}

As shown in Table~\ref{tab:main_results}, InternW0-$\Delta$ achieves the strongest overall performance, reaching 24.2\% SR and a stage score of 47.1 across all 20 tasks, outperforming $\pi_{0.5}$ and OpenWAM by 6.5 and 7.7 percentage points in SR, respectively. Its advantage is particularly pronounced on TM and IO, where it achieves the highest SRs of 19.6\% and 42.1\%, respectively, along with the highest stage scores of 51.4 and 83.5. While performance varies across operation families, with $\pi_{0.5}$ retaining an advantage in stage scores on HP and MD, InternW0-$\Delta$ consistently achieves the highest SR across all four demonstrated families. Nevertheless, all three models exhibit a substantial generalization gap on held-out zero-shot tasks, with SRs below 1\%. The non-zero stage scores indicate that these models can make partial progress on unseen tasks, but rarely complete them successfully.

To better localize these failures, Table~\ref{tab:stages} reports cumulative stage pass rates on representative tasks. The results reveal that task completion is often bottlenecked by later-stage precision and state constraints, rather than solely by the inability to initiate an operation. On Target-Mass Weighing (\texttt{\#14}), $\pi_{0.5}$ and OpenWAM achieve relatively high pass rates through the initial stages, reaching 67.5\% and 68.3\% at S3, respectively. However, their performance drops sharply at the final target-mass stage (S5), reaching only 0.0\% and 0.8\%, respectively. InternW0-$\Delta$ exhibits a different progression: despite lower pass rates at earlier stages, it achieves a higher final-stage pass rate of 1.7\%. A similar bottleneck is observed on the held-out Zero-Shot Weighing task (\texttt{\#20}), where all models struggle to satisfy the final mass constraint, with S5 pass rates of at most 5.0\%. On Centrifuge Tube Unloading (\texttt{\#08}), all models reliably open the lid (100.0\% at S1), but performance drops substantially when both tubes must be inserted into the rack, with S2 pass rates of 30.8\% for InternW0-$\Delta$, 6.7\% for OpenWAM, and 10.8\% for $\pi_{0.5}$. These results highlight the difficulty of maintaining precise state control throughout multi-step manipulation.

\subsection{Capability Analysis}
\label{sec:capability_analysis}

\begin{figure}[t]
\centering
\includegraphics[width=\textwidth]{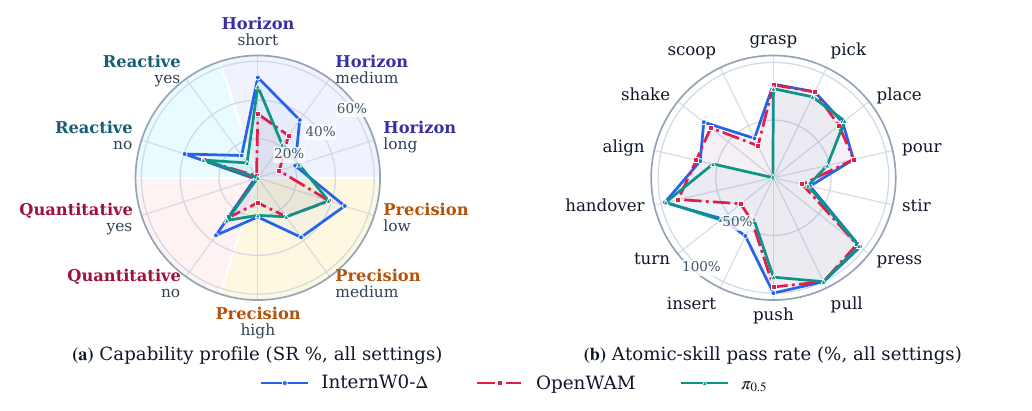}
\caption{\textbf{Capability analysis} across all within-task generalization settings of the 14 demonstrated tasks for \internw{}, \openwam{}, and \pizf{}: \textbf{(a)}~SR (\%) across horizon, precision, quantitative-target, and reaction-observation groups; \textbf{(b)}~occurrence-level atomic-skill pass rate (\%) over reached stages.}
\label{fig:capability}
\end{figure}

Figure~\ref{fig:capability}(a) reveals clear performance gaps across task characteristics. All three models exhibit substantial degradation as the task horizon increases, highlighting the challenge of reliable long-horizon execution. Performance also declines with increasing precision requirements, consistent with failures on precise insertion and target-mass constraints in Table~\ref{tab:stages}. Reactive tasks further expose the importance of visual state monitoring, where InternW0-$\Delta$ demonstrates the clearest advantage.

The atomic-skill breakdown in Figure~\ref{fig:capability}(b) further reveals distinct skill profiles. All models perform reliably on basic articulated interactions, particularly \emph{press}, \emph{pull}, and \emph{push}, but exhibit greater difficulty with fine-grained operations. InternW0-$\Delta$ shows advantages in \emph{insert} and \emph{shake},  while $\pi_{0.5}$ exhibits relative strengths in \emph{turn}. These complementary profiles suggest that no single model dominates all atomic skills, highlighting the need to improve fine-grained manipulation and long-horizon execution for reliable wet-lab operations.

\subsection{Within-Task Generalization and Zero-Shot Transfer}
\label{sec:gen_zeroshot}

\begin{table}[htbp]
\caption{Within-task generalization breakdown and per-task zero-shot evaluation.}
\label{tab:gen_zeroshot_stages}
\centering
\footnotesize
\setlength{\tabcolsep}{0pt}
\setlength{\aboverulesep}{1.2pt}
\setlength{\belowrulesep}{1.2pt}
\renewcommand{\arraystretch}{1.05}

\noindent\textbf{(a) Within-task generalization (14 demonstrated tasks)}\\[2pt]
\begin{tabular*}{\textwidth}{@{\extracolsep{\fill}}l c cc cc cc@{}}
\toprule
& & \multicolumn{2}{c}{\textbf{\internw{}}} & \multicolumn{2}{c}{\textbf{\openwam{}}} & \multicolumn{2}{c}{\textbf{\pizf{}}} \\
\cmidrule(lr){3-4}\cmidrule(lr){5-6}\cmidrule(l){7-8}
\textbf{Setting} & \textbf{Eps./run} & \textbf{SR} & \textbf{Score} & \textbf{SR} & \textbf{Score} & \textbf{SR} & \textbf{Score} \\
\midrule
C-only (configuration) & 140 & \textbf{33.6{\scriptsize$\pm$1.9}} & \textbf{60.5{\scriptsize$\pm$1.7}} & 23.1{\scriptsize$\pm$0.4} & 56.0{\scriptsize$\pm$0.4} & 25.5{\scriptsize$\pm$1.8} & 50.5{\scriptsize$\pm$1.7} \\
B-only (background) & 140 & \textbf{32.1{\scriptsize$\pm$1.2}} & \textbf{59.2{\scriptsize$\pm$0.6}} & 24.3{\scriptsize$\pm$1.4} & 57.4{\scriptsize$\pm$2.3} & 27.4{\scriptsize$\pm$2.1} & 53.2{\scriptsize$\pm$2.3} \\
I-only (instruction) & 140 & \textbf{35.5{\scriptsize$\pm$1.5}} & \textbf{61.2{\scriptsize$\pm$1.5}} & 24.8{\scriptsize$\pm$0.8} & 56.5{\scriptsize$\pm$1.6} & 24.0{\scriptsize$\pm$1.5} & 49.9{\scriptsize$\pm$0.3} \\
Mixed (C+B+I) & 140 & \textbf{35.5{\scriptsize$\pm$2.2}} & \textbf{61.7{\scriptsize$\pm$0.7}} & 21.4{\scriptsize$\pm$2.5} & 53.7{\scriptsize$\pm$3.1} & 24.0{\scriptsize$\pm$2.5} & 50.9{\scriptsize$\pm$0.1} \\
\midrule
\textit{All demonstrated settings} & 560 & \textbf{34.2{\scriptsize$\pm$0.4}} & \textbf{60.7{\scriptsize$\pm$0.5}} & 23.4{\scriptsize$\pm$0.5} & 55.9{\scriptsize$\pm$0.9} & 25.2{\scriptsize$\pm$1.6} & 51.1{\scriptsize$\pm$0.1} \\
\bottomrule
\end{tabular*}
\vspace{8pt}

\noindent\textbf{(b) Zero-shot  transfer  (6 Held-out tasks)}\\[2pt]
\begin{tabular*}{\textwidth}{@{\extracolsep{\fill}}r l cc cc cc@{}}
\toprule
& & \multicolumn{2}{c}{\textbf{\internw{}}} & \multicolumn{2}{c}{\textbf{\openwam{}}} & \multicolumn{2}{c}{\textbf{\pizf{}}} \\
\cmidrule(lr){3-4}\cmidrule(lr){5-6}\cmidrule(l){7-8}
\textbf{\#} & \textbf{Zero-Shot Task} & \textbf{SR} & \textbf{Score} & \textbf{SR} & \textbf{Score} & \textbf{SR} & \textbf{Score} \\
\midrule
15 & Oven Retrieval, Transfer \& Shaking & 0.0{\scriptsize$\pm$0.0} & \textbf{49.3{\scriptsize$\pm$1.2}} & 0.0{\scriptsize$\pm$0.0} & 3.0{\scriptsize$\pm$0.0} & 0.0{\scriptsize$\pm$0.0} & 25.2{\scriptsize$\pm$1.5} \\
16 & MOF Funnel Transfer \& Stirrer & 0.0{\scriptsize$\pm$0.0} & 0.0{\scriptsize$\pm$0.0} & 0.0{\scriptsize$\pm$0.0} & 0.0{\scriptsize$\pm$0.0} & 0.0{\scriptsize$\pm$0.0} & 0.0{\scriptsize$\pm$0.0} \\
17 & Evaporative-Crystallization Setup & 0.0{\scriptsize$\pm$0.0} & 0.0{\scriptsize$\pm$0.0} & 0.0{\scriptsize$\pm$0.0} & 0.0{\scriptsize$\pm$0.0} & 0.0{\scriptsize$\pm$0.0} & 0.0{\scriptsize$\pm$0.0} \\
18 & Copper-Sulfate Dissolution & 0.0{\scriptsize$\pm$0.0} & 0.0{\scriptsize$\pm$0.0} & 0.0{\scriptsize$\pm$0.0} & 0.0{\scriptsize$\pm$0.0} & 0.0{\scriptsize$\pm$0.0} & 0.0{\scriptsize$\pm$0.0} \\
19 & Silver-Mirror Water-Bath Test & 0.0{\scriptsize$\pm$0.0} & 17.2{\scriptsize$\pm$0.8} & 0.0{\scriptsize$\pm$0.0} & \textbf{29.6{\scriptsize$\pm$4.2}} & 0.0{\scriptsize$\pm$0.0} & 21.3{\scriptsize$\pm$3.8} \\
20 & Target Mass, Held-Out Setpoint & \textbf{5.0{\scriptsize$\pm$5.0}} & 26.2{\scriptsize$\pm$3.1} & 1.7{\scriptsize$\pm$2.9} & \textbf{43.5{\scriptsize$\pm$6.1}} & 0.0{\scriptsize$\pm$0.0} & 35.7{\scriptsize$\pm$7.1} \\
\midrule
& \textit{Average (6 zero-shot tasks)} & \textbf{0.8{\scriptsize$\pm$0.8}} & \textbf{15.5{\scriptsize$\pm$0.3}} & 0.3{\scriptsize$\pm$0.5} & 12.7{\scriptsize$\pm$0.3} & 0.0{\scriptsize$\pm$0.0} & 13.7{\scriptsize$\pm$0.5} \\
& \textit{Average (all 20 tasks)} & \textbf{24.2{\scriptsize$\pm$0.4}} & \textbf{47.1{\scriptsize$\pm$0.5}} & 16.5{\scriptsize$\pm$0.3} & 42.9{\scriptsize$\pm$0.6} & 17.7{\scriptsize$\pm$1.1} & 39.9{\scriptsize$\pm$0.1} \\
\bottomrule
\end{tabular*}
\end{table}

\paragraph{Generalization.} 
Across the four test settings (C-only, B-only, I-only, and Mixed), InternW0-$\Delta$ consistently outperforms the other models, maintaining 32.1--35.5\% SR and 59.2--61.7 stage scores, as presented in Table~\ref{tab:gen_zeroshot_stages}. Notably, its performance remains stable under simultaneous variations in configuration, background, and instruction (Mixed), whereas OpenWAM and $\pi_{0.5}$ achieve only 21.4\% and 24.0\% SR, respectively. 
These results demonstrate stronger robustness to variations within familiar tasks.
However, within-task robustness does not directly translate into cross-task generalization. On the six held-out tasks, all three models achieve near-zero average SR (0.0--0.8\%), despite non-zero stage scores (12.7--15.5), indicating limited but observable transfer of previously learned capabilities.

\paragraph{Zero-Shot Transfer Patterns.}
The results reveal two distinct transfer patterns. When unseen tasks begin with familiar operation sequences, models can reuse demonstrated skills but struggle with novel continuations or constraints. For example, \emph{Oven Retrieval, Transfer \& Shaking} (\texttt{\#15}) and \emph{Silver-Mirror Water-Bath Test} (\texttt{\#19}) share initial operations with demonstrated tasks, yielding partial stage scores of 17.2--49.3. Similarly, on \emph{Target-Mass, Held-Out Setpoint} (\texttt{\#20}), models partially reuse the demonstrated weighing procedure, 26.2--43.5 stage scores, but rarely satisfy the unseen $0.12{\pm}0.02\,\mathrm{g}$ constraint, 0.0--5.0\% SR. In contrast, tasks \texttt{\#16}--\texttt{\#18} receive zero scores across all models from the outset, despite comprising atomic skills individually present in demonstrated tasks. These tasks require recombining familiar skills under novel object configurations, such as mounting a funnel onto a flask rather than a reagent bottle, or transferring solid crystals into a beaker rather than onto a weighing pan as in demonstrated tasks.
This contrast exposes a key limitation of current models: they can partially reuse familiar operation sequences, but struggle to compose known skills into workflows involving unfamiliar object configurations and task constraints.

\subsection{Visual-Feedback Ablations}
\label{sec:visual_ablations}

\begin{figure}[t]
\centering
\includegraphics[width=0.94\textwidth]{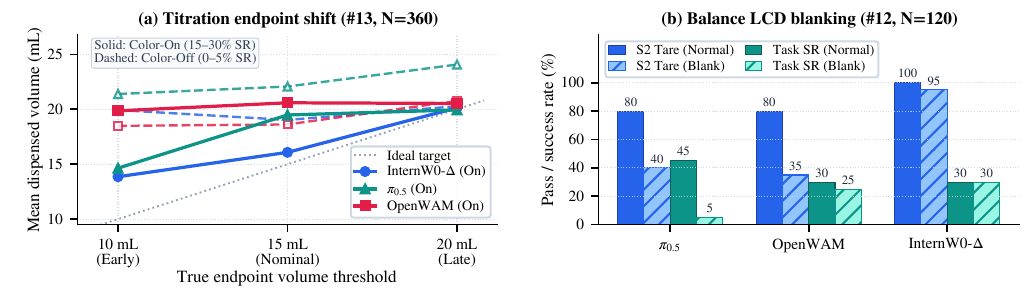}
\caption{Visual-feedback ablations across two wet-lab tasks.
(a) Dispensed titrant volume under different endpoint settings
with normal (Color-On) and disabled (Color-Off) reaction-color
feedback. Solid and dashed lines denote Color-On and Color-Off,
respectively.
(b) Stage S2 valid tare rate and final task success rate (SR)
with visible (LCD-Normal) and hidden (LCD-Blank) balance
readouts.
}
\label{fig:visual_ablations}
\end{figure}

\begin{table}[t]
\caption{Visual-feedback ablations evaluating endpoint adaptation in titration (\texttt{\#13}, 20 episodes/cell) and intermediate-state verification in solid weighing (\texttt{\#12}, 20 episodes/condition). In (a,b): SR = task success rate (\%); Disp.\ (mL) = mean dispensed titrant volume; Over.\ (\%) = overshoot rate (dispensing past the pale-pink endpoint into deep magenta); $\Delta\mathrm{SR}$ (pp) = SR change from \emph{Color-On} to \emph{Color-Off}; $\Delta\mathrm{Disp.}$ = Early ($10\,\mathrm{mL}$) to Late ($20\,\mathrm{mL}$) volume shift under \emph{Color-On} / \emph{Color-Off}. In (c): S2 Valid Tare = rate of valid Stage~2 taring (zeroing the empty weighing pan before pouring); Net Mass (g) = mean final balance readout at episode end (target: $4.0$--$5.0\,\mathrm{g}$ for five particles; without taring, the readout is $\sim54\,\mathrm{g}$, whereas discarding the pan after taring yields $\sim-49\,\mathrm{g}$); Steps = mean control steps per episode.}
\label{tab:visual_ablations}
\centering
\footnotesize
\setlength{\tabcolsep}{0pt}
\setlength{\aboverulesep}{0.8pt}
\setlength{\belowrulesep}{0.8pt}
\renewcommand{\arraystretch}{0.96}

\noindent\textbf{(a) Per-endpoint titration color-cue ablation.}\\[2pt]
\begin{tabular*}{\textwidth}{@{\extracolsep{\fill}}l l cccc cccc@{}}
\toprule
& & \multicolumn{4}{c}{\textbf{Color-On (normal pink transition)}} & \multicolumn{4}{c}{\textbf{Color-Off (color change disabled)}} \\
\cmidrule(lr){3-6}\cmidrule(l){7-10}
\textbf{Model} & \textbf{True Endpoint} & \textbf{SR (\%)} & \textbf{Score} & \textbf{Disp.\ (mL)} & \textbf{Over.\ (\%)} & \textbf{SR (\%)} & \textbf{Score} & \textbf{Disp.\ (mL)} & \textbf{Over.\ (\%)} \\
\midrule
\multirow{3}{*}{\textbf{\internw{}}} & Early ($10\,\mathrm{mL}$) & 30.0 & 46.0 & 13.86 & 45 & 0.0 & 26.0 & 19.93 & 75 \\
 & Nominal ($15\,\mathrm{mL}$) & 20.0 & 42.0 & 16.08 & 35 & 5.0 & 32.0 & 19.03 & 65 \\
 & Late ($20\,\mathrm{mL}$) & 15.0 & 38.0 & 20.13 & 50 & 5.0 & 29.0 & 20.28 & 55 \\
\cmidrule(l){1-10}
\multirow{3}{*}{\textbf{\pizf{}}} & Early ($10\,\mathrm{mL}$) & 30.0 & 46.0 & 14.64 & 55 & 0.0 & 19.0 & 21.39 & 90 \\
 & Nominal ($15\,\mathrm{mL}$) & 25.0 & 44.0 & 19.48 & 65 & 5.0 & 23.0 & 22.07 & 85 \\
 & Late ($20\,\mathrm{mL}$) & 20.0 & 41.0 & 19.94 & 45 & 0.0 & 22.0 & 24.07 & 85 \\
\cmidrule(l){1-10}
\multirow{3}{*}{\textbf{\openwam{}}} & Early ($10\,\mathrm{mL}$) & 10.0 & 33.0 & 19.86 & 85 & 5.0 & 33.0 & 18.49 & 80 \\
 & Nominal ($15\,\mathrm{mL}$) & 0.0 & 25.0 & 20.59 & 80 & 0.0 & 27.0 & 18.62 & 60 \\
 & Late ($20\,\mathrm{mL}$) & 0.0 & 27.0 & 20.53 & 45 & 0.0 & 25.0 & 20.76 & 45 \\
\bottomrule
\end{tabular*}
\vspace{6pt}

\noindent\textbf{(b) Aggregated model-level titration color-cue ablation.}\\[2pt]
\begin{tabular*}{\textwidth}{@{\extracolsep{\fill}}l c c c c c@{}}
\toprule
\textbf{Model} & \shortstack{\textbf{Color-On}\\\textbf{SR / Score ($n{=}60$)}} & \shortstack{\textbf{Color-Off}\\\textbf{SR / Score ($n{=}60$)}} & \shortstack{\textbf{$\Delta\mathrm{SR}$}\\\textbf{(Off$-$On)}} & \shortstack{\textbf{$\Delta\mathrm{Disp.}$}\\\textbf{($10{\to}20\,\mathrm{mL}$, On / Off)}} & \shortstack{\textbf{Mean Over.}\\\textbf{(On$\to$Off)}} \\
\midrule
\textbf{\internw{}} & 21.7 / 42.0 & \textbf{3.3} / \textbf{29.0} & $-$18.4\,pp & \textbf{$+$6.27} / \textbf{$+$0.35\,ml}\, & 43.3\%$\to$65.0\% ($+$21.7) \\
\textbf{\pizf{}} & \textbf{25.0} / \textbf{43.7} & 1.7 / 21.3 & \textbf{$-$23.3\,pp} & $+$5.30 / $+$2.68\,$\mathrm{mL}$ & 55.0\%$\to$86.7\% ($+$31.7) \\
\textbf{\openwam{}} & 3.3 / 28.3 & 1.7 / 28.3 & $-$1.6\,pp & $+$0.67 / $+$2.27\,$\mathrm{mL}$ & 70.0\%$\to$61.7\% ($-$8.3) \\
\bottomrule
\end{tabular*}
\vspace{6pt}

\noindent\textbf{(c) Effect of hiding the balance display on taring.}\\[2pt]
{\scriptsize
\begin{tabular*}{\textwidth}{@{\extracolsep{\fill}}l c ccc ccc@{}}
\toprule
& \textbf{S2 Valid Tare} & \multicolumn{3}{c}{\textbf{LCD-Normal (visible readout)}} & \multicolumn{3}{c}{\textbf{LCD-Blank (digital readout hidden)}} \\
\cmidrule(lr){3-5}\cmidrule(l){6-8}
\textbf{Model} & \textbf{(Norm.$\to$Blank, \%)} & \textbf{SR / Score} & \textbf{Net Mass (g)} & \textbf{Steps} & \textbf{SR / Score} & \textbf{Net Mass (g)} & \textbf{Steps} \\
\midrule
\textbf{\internw{}} & 100.0 (20/20) $\to$ 95.0 (19/20) & 30.0 / 47.5 & $-$1.30 & 3,363 & 30.0 / 35.5 & $-$1.19 & 3,376 \\
\textbf{\pizf{}} & 80.0 (16/20) $\to$ 40.0 (8/20) & 45.0 / 54.0 & $+$5.54 & 3,066 & 5.0 / 23.5 & $+$9.01 & 3,948 \\
\textbf{\openwam{}} & 80.0 (16/20) $\to$ 35.0 (7/20) & 30.0 / 42.5 & $+$11.53 & 3,486 & 25.0 / 33.0 & $+$33.96 & 3,504 \\
\bottomrule
\end{tabular*}}
\end{table}

To examine whether policies adapt their actions to visual feedback rather than rely on fixed execution patterns, we conduct two controlled ablations using frozen 100k checkpoints under identical physics and evaluation criteria. The first intervenes on reaction-color feedback during titration, testing adaptation to changing chemical endpoints; the second hides the balance readout during weighing, testing whether policies use numerical feedback to verify intermediate states.

\paragraph{Do policies adapt titration to visual endpoint cues?}
On \emph{Color-Endpoint Titration} (\texttt{\#13}), we vary the true endpoint volume across Early ($10\,\mathrm{mL}$), Nominal ($15\,\mathrm{mL}$,  standard training endpoint), and Late ($20\,\mathrm{mL}$) settings, and compare normal pink-indicator rendering (\emph{Color-On}) against disabled color transitions (\emph{Color-Off}), with 20 episodes per condition.

As shown in Figure~\ref{fig:visual_ablations}(a) and Table~\ref{tab:visual_ablations}(a,b), \internw{} and \pizf{} adapt their dispensing volumes to shifted endpoints under Color-On, with Early-to-Late increases of 6.27\,mL and 5.30\,mL, respectively. Without color feedback, these changes decrease to 0.35\,mL and 2.68\,mL, respectively, indicating reduced endpoint adaptation. This is accompanied by substantial performance degradation: mean SR drops from 21.7\% to 3.3\% for \internw{} and from 25.0\% to 1.7\% for \pizf{}, while mean overshoot rates increase from 43.3\% to 65.0\% and from 55.0\% to 86.7\%, respectively. In contrast, \openwam{} exhibits a small volume change under Color-On (0.67\,mL) and a larger change under Color-Off (2.27\,mL), while remaining near zero SR in both conditions (3.3\% and 1.7\%). These results suggest that \internw{} and \pizf{} rely on visual reaction-color cues to adapt dispensing and determine when to terminate titration, whereas \openwam{} exhibits substantially weaker sensitivity to endpoint shifts under Color-On in this task.

\paragraph{Do policies use the balance readout to verify intermediate states?}
On \emph{Whole-Sample Solid Weighing} (\texttt{\#12}), we hide the digital balance readout while keeping the physical weighing process and evaluation unchanged, comparing \emph{LCD-Normal} and \emph{LCD-Blank} over 20 episodes per condition.

As illustrated in Figure~\ref{fig:visual_ablations}(b) and Table~\ref{tab:visual_ablations}(c), hiding the display reduces valid Stage~2 (S2) taring for \pizf{} from 80.0\% to 40.0\% and for \openwam{} from 80.0\% to 35.0\%, while \internw{} remains relatively stable at 100.0\% and 95.0\%, respectively. The resulting behaviors differ substantially. \pizf{} frequently waits for a visible zero reading, increasing the average episode length from 3,066 to 3,948 steps and reducing SR from 45.0\% to 5.0\%. \openwam{}, by contrast, proceeds with subsequent pouring despite unsuccessful taring in 12 of 20 trials, increasing the mean final mass from $+11.53\,\mathrm{g}$ to $+33.96\,\mathrm{g}$. \internw{} maintains a 30.0\% SR under both conditions, although its stage score decreases from 47.5 to 35.5. This suggests that its tare execution is less dependent on the visible numerical readout, while the stage-score reduction indicates that other aspects of task execution remain sensitive to the missing feedback.

Together, these ablations reveal distinct patterns of visual-feedback utilization across models. Reaction-color feedback supports adaptive control toward changing chemical endpoints, whereas numerical readouts support explicit verification of intermediate physical states. The models differ not only in their sensitivity to these visual cues, but also in how they respond when the cues become unavailable, highlighting the importance of both state-dependent action adaptation and intermediate-state verification for reliable wet-lab manipulation.

\section{Conclusion and Future Work}
\label{sec:conclusion}

We introduced a 20-task dual-arm benchmark for evaluating embodied agents
on wet-lab operations and experimental procedures.
The benchmark organizes tasks around reusable laboratory operations,
separates controlled within-task generalization from zero-shot transfer to
held-out tasks, and characterizes execution requirements through horizon,
precision, quantitative-target, and reaction-observation dimensions.
Manipulation is coupled directly to evolving experimental states,
including liquid transfer, quantitative instrument feedback, and
procedure-conditioned appearance changes.
The same simulated states drive both policy-visible feedback and task
evaluation, allowing success to reflect experimental outcomes rather than
motion completion alone.
Together with task-level success, stage scores, and visual-feedback ablations,
this provides a structured basis for identifying where current
vision-language-action and world-action models succeed or fail in
wet-lab execution.

{\small
\setlength{\bibsep}{4pt}
\bibliography{main}

@article{darvish2026matterix,
  title={{MATTERIX}: toward a digital twin for robotics-assisted chemistry laboratory automation},
  author={Darvish, Kourosh and Sohal, Arjun and Mandal, Abhijoy and Fakhruldeen, Hatem and Radulov, Nikola and Zhou, Zhengxue and Veeramani, Satheeshkumar and Choi, Joshua and Han, Sijie and Zhang, Brayden and others},
  journal={Nature Computational Science},
  volume={6},
  number={1},
  pages={67--82},
  year={2026}
}

@article{li2024chemistry3d,
  title={{Chemistry3D}: Robotic Interaction Benchmark for Chemistry Experiments},
  author={Li, Shoujie and Huang, Yan and Guo, Changqing and Wu, Tong and Zhang, Jiawei and Zhang, Linrui and Ding, Wenbo},
  journal={arXiv preprint arXiv:2406.08160},
  year={2024}
}

@inproceedings{lan2025autobio,
  title={{AutoBio}: A Simulation and Benchmark for Robotic Automation in Digital Biology Laboratory},
  author={Lan, Zhiqian and Jiang, Yuxuan and Wang, Ruiqi and Xie, Xuanbing and Zhang, Rongkui and Zhu, Yicheng and Li, Peihang and Yang, Tianshuo and Chen, Tianxing and Gao, Haoyu and others},
  booktitle={International Conference on Learning Representations},
  year={2026}
}

@article{li2025labutopia,
  title={{LabUtopia}: High-Fidelity Simulation and Hierarchical Benchmark for Scientific Embodied Agents},
  author={Li, Rui and Hu, Zixuan and Qu, Wenxi and Zhang, Jinouwen and Yin, Zhenfei and Zhang, Sha and Huang, Xuantuo and Wang, Hanqing and Wang, Tai and Pang, Jiangmiao and others},
  journal={Advances in Neural Information Processing Systems},
  volume={38},
  year={2026}
}

@article{wu2026labimus,
  title={{Labimus}: A Simulation and Benchmark for Humanoid Dexterous Manipulation in Chemical Laboratory},
  author={Wu, Yuhan and Jin, Zhao and Li, Tao and Zhang, Yuheng and Wang, Zhichao and Wang, Shuo and Jiang, Jun and Li, Xiaobo and Zhang, Yanyong and Tang, Jian and others},
  journal={arXiv preprint arXiv:2606.31037},
  year={2026}
}

@article{pang2026atombridge,
  title={{AtomBridge}: Agentic {VLA} Inference Plugin for Long-Horizon Tasks in Scientific Experiments},
  author={Pang, Yiwen and Zhou, Bo and Li, Changjin and Wang, Xuanhao and Xu, Shengxiang and Wang, Deng-Bao and Zhang, Min-Ling and Di, Shimin},
  journal={arXiv preprint arXiv:2602.09430},
  year={2026}
}

@inproceedings{gao2025genmanip,
  title={{GenManip}: {LLM}-Driven Simulation for Generalizable Instruction-Following Manipulation},
  author={Gao, Ning and Chen, Yilun and Yang, Shuai and Chen, Xinyi and Tian, Yang and Li, Hao and Huang, Haifeng and Wang, Hanqing and Wang, Tai and Pang, Jiangmiao},
  booktitle={Proceedings of the IEEE/CVF Conference on Computer Vision and Pattern Recognition},
  pages={12187--12198},
  year={2025}
}

@article{hunyuan3d2025hunyuan3d,
  title={{Hunyuan3D 2.1}: From Images to High-Fidelity {3D} Assets with Production-Ready {PBR} Material},
  author={Yang, Shuhui and Yang, Mingxin and Feng, Yifei and Huang, Xin and Zhang, Sheng and He, Zebin and Luo, Di and Liu, Haolin and Zhao, Yunfei and others},
  journal={arXiv preprint arXiv:2506.15442},
  year={2025}
}

@article{intelligence2025pi05,
  title={{$\pi_{0.5}$}: A Vision-Language-Action Model with Open-World Generalization},
  author={{Physical Intelligence} and others},
  journal={arXiv preprint arXiv:2504.16054},
  year={2025}
}

@article{wang2026openwam,
  title={{OpenWAM}: An Open, Modular Exploration Towards Systematic World-Action Model Pretraining},
  author={Wang, Yuran and Huang, Siqiao and Li, Mingleyang and Zhang, Chenhao and Liang, Jiaqi and Jin, Weiyang and Chen, Yue and Chi, Xuemin and Zhou, Donghao and Yu, Qize and Wang, Yu-Kai and Rui, Yuhan and Yao, Shenzhe and Yuan, Zhen and Shen, Zhenhao and Zhu, Kefei and Zhu, Zijie and Gao, Ning and Chi, Xiaowei and He, Guanqi and Zhang, Shanghang and Dong, Hao and Shao, Lin and Zhao, Hang},
  journal={arXiv preprint arXiv:2609.07398},
  year={2026}
}

@article{miao2026internw0delta,
  title={{InternW0-$\Delta$}: A World Action Model Bridging Predictive Dynamics and Actions with {20K+} Hours of Open Data},
  author={Miao, Xingyu and Li, Zizun and Fang, Baole and Song, Kaiwen and Wang, Tenghui and Zhang, Hanxue and Wang, Yating and Li, Xudong and He, Yuping and Wei, Xueyuan and Gao, Chao and Yang, Xijie and Xu, Yingxiang and Ren, Kerui and Guo, Wenqi and Zhou, Jianjun and Wang, Xinzhe and Zhao, Weiguang and Yang, Ni and Cai, Zetao and Xue, Yufei and Li, Hengjie and He, Zeyu and Zhou, Yuanzhen and Fu, Rong and Zhang, Jianyang and Cui, Siwei and Huang, Fuxian and Zhou, Yunsong and Gao, Xing and Yao, Yifei and Yu, Qiaojun and Li, Kailin and Zhou, Ming and Huang, Mu and Li, Xinyue and Cui, Wenze and Jiang, Bingqi and Zhu, Xueyue and Dong, Junting and Guo, Haoyu and Lu, Tao and Yu, Mulin and Zhou, Bowen and Zhao, Bin and Xue, Tianfan and Zhang, Weinan and Shen, Chunhua},
  journal={arXiv preprint arXiv:2609.31394},
  year={2026}
}

@article{nasiriany2026robocasa365,
  title={{RoboCasa365}: A Large-Scale Simulation Framework for Training and Benchmarking Generalist Robots},
  author={Nasiriany, Soroush and Nasiriany, Sepehr and Maddukuri, Abhiram and Zhu, Yuke},
  journal={arXiv preprint arXiv:2603.04356},
  year={2026}
}

@article{chen2025robotwin2,
  title={{RoboTwin 2.0}: A Scalable Data Generator and Benchmark with Strong Domain Randomization for Robust Bimanual Robotic Manipulation},
  author={Chen, Tianxing and Chen, Zanxin and Chen, Baijun and Cai, Zijian and Liu, Yibin and Li, Zixuan and Liang, Qiwei and Lin, Xianliang and Ge, Yiheng and Gu, Zhenyu and others},
  journal={arXiv preprint arXiv:2506.18088},
  year={2025}
}
}

\vspace{1.0em}
\appendix
\section{Interactive Simulation Implementation Details}
\label{app:simulation_details}

This section details the simulation components from Section~\ref{sec:simulation}: asset construction and admission in Lab2Sim, reusable OmniGraph interaction bindings, shared-state observation and scoring, the robot setup and demonstration pipeline, and the full per-task evaluation across all 14 demonstrated tasks.

\subsection{Lab2Sim Asset Compilation and Admission}
\label{app:lab2sim}

Given a text, image, or video request, Lab2Sim retrieves reference dimensions and product evidence to build an explicit asset specification before 3D generation.
Each specification records the fields needed for physical manipulation: metric scale, rigid-link decomposition, joint types and limits, graspable regions, support surfaces, and control elements such as buttons, doors, or stopcocks.

Generated USD candidates must pass four admission checks against this specification before entering any benchmark scene: metric geometry and scale, joint articulation ranges, stable PhysX stepping under contact, and operable control interfaces.
When a candidate fails a check, the detected mismatch is fed back to repair the asset instead of weakening the specification.
Admitted assets provide validated rigid and articulated bodies, while liquid, reaction, and instrument dynamics are attached afterward through the interaction graphs below.

\subsection{Reusable Interaction Graphs}
\label{app:interaction_graphs}

Experimental dynamics are implemented as reusable OmniGraph action graphs bound
to the task-relevant prims of admitted assets. The graphs are stepped together
with the physics simulation and maintain the experimental states used both for
policy-visible feedback and for evaluation. To use a graph in a new scene, we bind its target prim paths and task parameters instead of writing custom per-task callbacks. Table~\ref{tab:interaction_bindings} summarizes the three interaction classes
used in the benchmark.

\begin{table}[t]
\centering
\caption{Reusable interaction bindings for evolving experimental states.
The same simulated states determine policy-visible feedback and evaluation
predicates.}
\label{tab:interaction_bindings}
\footnotesize
\setlength{\tabcolsep}{6pt}
\renewcommand{\arraystretch}{1.15}
\begin{tabularx}{\textwidth}{@{}>{\raggedright\arraybackslash}p{0.22\textwidth}X X@{}}
\toprule
\textbf{Interaction} &
\textbf{Maintained state} &
\textbf{Observable / evaluated outcome} \\
\midrule
Liquid transfer and containment &
PBD liquid particles, vessel occupancy, transferred and spilled volume,
and articulated flow controls such as the burette stopcock &
Visible liquid transfer and surface state; transferred-volume,
vessel-retention, and spill checks (e.g., $\ge 80\%$ transfer in \texttt{\#06} and $\ge 95\%$ two-vessel retention in \texttt{\#04}) \\
\addlinespace[4pt]
Reaction-conditioned appearance &
Procedure-dependent reaction progress conditioned on events such as mixing,
immersion, waiting, or shaking &
Visible color, precipitate, or surface change; reaction-state and
endpoint predicates with per-episode randomized latency / volume thresholds \\
\addlinespace[4pt]
Quantitative instrument feedback &
Pan occupancy, accumulated mass, and tare offset $m_0$ &
Rendered balance readout; target-mass and weighing predicates ($0.20{\pm}0.02\,\mathrm{g}$ demonstrated; $0.12{\pm}0.02\,\mathrm{g}$ zero-shot) \\
\bottomrule
\end{tabularx}
\end{table}

\paragraph{Liquid transfer and containment.}
Liquids are represented using PhysX PBD particle sets initialized inside vessel
volumes. Transfer is driven directly by tilting and pouring the vessels instead of scripted visual transitions. The interaction graph tracks the
amount of liquid associated with each vessel and the residual volume outside
valid containers, which is treated as spill.

Across liquid-handling tasks, the same particle-tracking graph evaluates transfer progress, vessel retention, and spill limits---for example, checking two-vessel fluid retention in \textit{Controlled Flask-to-Cylinder Transfer} (\texttt{\#04}), transferred volume and glass-rod immersion in \textit{Liquid Transfer and Stirring} (\texttt{\#05}), and pouring through a seated funnel in \textit{Funnel-Assisted Liquid Transfer} (\texttt{\#06}); exact per-stage thresholds are listed in Appendix~\ref{app:tasks}.
For \textit{Color-Endpoint Titration} (\texttt{\#13}), liquid flow is gated by the articulated burette stopcock, so dispensing starts and stops directly with the robot's manipulation.

\paragraph{Reaction-conditioned appearance.}
Reaction-visible tasks update material appearance based on procedure-specific state
conditions. These transitions are written directly to the simulated liquid or
surface material and are therefore observable through the same RGB observations
provided to the agent.

For \textit{Color-Endpoint Titration}, the relevant terminal observation is a
stable pale-pink endpoint after the stopcock has been closed (triggered within a per-episode sampled dispensed-volume window so fixed-duration stopcock turning either undershoots or overshoots into deep magenta). In the
\textit{Fehling Water-Bath Test}, reaction progress begins only after the test
tube satisfies the required immersion condition, with the reaction latency
sampled per episode. In the \textit{Blue-Bottle Redox Cycle}, the graph models
the transition from blue to colorless while standing and the return to blue
after shaking. The held-out \textit{Silver-Mirror Water-Bath Test} reuses the
same event-conditioned appearance mechanism for surface formation.

\paragraph{Quantitative instrument feedback.}
The analytical balance maintains the mass currently supported by the pan and a
tare offset $m_0$. Pressing tare stores the current mass as $m_0$, and the
display reports the resulting relative mass. The displayed value is rendered
in the scene and must therefore be observed visually by the policy.

In \textit{Whole-Sample Solid Weighing} (\texttt{\#12}), stage checks track placing the empty bottle on the pan, pressing tare, pouring all five solid particles from the weighing boat into the bottle, and returning the filled bottle to the balance. In
\textit{Target-Mass Powder Weighing}, success additionally requires the displayed
mass to fall within the prescribed target interval ($0.20{\pm}0.02\,\mathrm{g}$). The zero-shot
\textit{Target-Mass Weighing at a Held-Out Setpoint} reuses the same balance
interaction while changing the quantitative target to $0.12{\pm}0.02\,\mathrm{g}$, allowing cross-task
generalization to be evaluated without introducing a new instrument model.

\subsection{Shared State for Observation and Evaluation}
\label{app:shared_state}

Each interaction graph drives visual rendering and evaluation checks from the same underlying state variables: particle counts determine both rendered fluid levels and spill scores, reaction progress governs both shader transitions and endpoint checks, and pan mass updates both the digital display and target-mass grading.

Adding a new task requires three pieces: admitted robot-ready assets, bindings from those assets to reusable interaction graphs, and task-specific stage and terminal checks over the resulting states.
Because OmniGraph separates physical and chemical state updates from visual rendering, we can selectively hide visual cues---such as flask color changes or balance digits---at episode reset without changing object assets, physics trajectories, or evaluation scoring (Section~\ref{sec:visual_ablations}).

\subsection{Embodiment and Demonstration Synthesis}
\label{app:repro}

\paragraph{Robot platform and observation setup.}
All 20 benchmark tasks use a fixed-base dual-arm ARX Lift2 platform (14-DoF), equipped with two 6-DoF manipulators and parallel-jaw grippers operating in a continuous joint and gripper action space.
Policies receive proprioceptive joint states and visual observations from four cameras: a top-view camera and two wrist cameras, plus an over-look camera,  each at $640{\times}480$ and $15\,\mathrm{Hz}$. No privileged simulator state or ground-truth object poses are provided. Rigid, articulated, and PBD particle dynamics are stepped synchronously in PhysX, and executing 500 successful closed-loop demonstrations per demonstrated task confirms that every task is kinematically reachable and graspable with this dual-arm setup.

\paragraph{Demonstration generation and controlled C/B/I splits.}
For each of the 14 demonstrated tasks, the 500 verified training rollouts in Table~\ref{tab:data_protocol} sample combinations from pools of 50 task-configuration layouts, covering vessel and instrument poses within workspace bounds, initial reagent quantities, and per-episode reaction timing or volume parameters, together with 10 tabletop and lighting backgrounds and 20 semantically aligned instruction phrasings.
Trajectories are synthesized by combining CuRobo collision-free motion planning~\citep{gao2025genmanip} with keyframe manipulation primitives over task affordances; each candidate rollout is executed in closed-loop simulation and retained only if all stage predicates and the terminal task predicate succeed, producing $7{,}000$ verified demonstrations totaling roughly $100$ hours.
Within-task evaluation episodes across the C-only, B-only, I-only, and Mixed splits (10 episodes per split per task) draw from held-out configuration seeds, unseen background textures and HDRI lighting, and held-out instruction templates disjoint from the training pool.
All three evaluated policies run from identical initial scene states under fixed task-specific horizon budgets, ranging from $1{,}000$ steps for stopper removal to $4{,}500$ steps for multi-stage funnel transfer and centrifuge tasks.
During policy fine-tuning, we disable color and photometric image augmentations so that subtle indicator color changes are preserved.

\begin{table}[tp]
\caption{Per-task evaluation on the 14 demonstrated tasks: SR (\%) and stage score (0--100), reported as $\text{mean}{\pm}\text{std}$ across three independent runs for \internw{}, \openwam{}, and \pizf{}.}
\label{tab:app_demo_full}
\centering
\footnotesize
\setlength{\tabcolsep}{0pt}
\renewcommand{\arraystretch}{1.02}
\begin{tabular*}{\textwidth}{@{\extracolsep{\fill}}r l c cc cc cc@{}}
\toprule
& & & \multicolumn{2}{c}{\textbf{\internw{}}} & \multicolumn{2}{c}{\textbf{\openwam{}}} & \multicolumn{2}{c}{\textbf{\pizf{}}} \\
\cmidrule(lr){4-5}\cmidrule(lr){6-7}\cmidrule(l){8-9}
\textbf{\#} & \textbf{Task} & \textbf{Fam.} & \textbf{SR} & \textbf{Score} & \textbf{SR} & \textbf{Score} & \textbf{SR} & \textbf{Score} \\
\midrule
01 & Magnetic Stirring Setup & HP & 90.0{\scriptsize$\pm$0.0} & 92.3{\scriptsize$\pm$1.5} & \textbf{90.8{\scriptsize$\pm$2.9}} & 95.0{\scriptsize$\pm$2.2} & 78.3{\scriptsize$\pm$3.8} & \textbf{95.6{\scriptsize$\pm$0.9}} \\
02 & Bimanual Stopper Removal & HP & \textbf{73.3{\scriptsize$\pm$8.0}} & \textbf{82.1{\scriptsize$\pm$3.8}} & 64.2{\scriptsize$\pm$8.8} & 77.5{\scriptsize$\pm$6.2} & 65.8{\scriptsize$\pm$5.2} & 74.6{\scriptsize$\pm$2.6} \\
03 & Fehling Water-Bath Test & HP & \textbf{1.7{\scriptsize$\pm$1.4}} & 22.5{\scriptsize$\pm$1.6} & 0.0{\scriptsize$\pm$0.0} & 24.6{\scriptsize$\pm$1.4} & 0.0{\scriptsize$\pm$0.0} & \textbf{32.1{\scriptsize$\pm$1.1}} \\
04 & Flask-to-Cylinder Transfer & TM & \textbf{46.7{\scriptsize$\pm$2.9}} & \textbf{71.8{\scriptsize$\pm$1.5}} & 25.0{\scriptsize$\pm$4.3} & 57.2{\scriptsize$\pm$3.1} & 4.2{\scriptsize$\pm$3.8} & 16.8{\scriptsize$\pm$2.3} \\
05 & Liquid Transfer \& Stirring & TM & \textbf{20.8{\scriptsize$\pm$1.4}} & 43.4{\scriptsize$\pm$1.3} & 13.3{\scriptsize$\pm$2.9} & \textbf{46.2{\scriptsize$\pm$4.2}} & 10.8{\scriptsize$\pm$8.0} & 27.9{\scriptsize$\pm$4.3} \\
06 & Funnel-Assisted Transfer & TM & 0.0{\scriptsize$\pm$0.0} & \textbf{53.8{\scriptsize$\pm$0.8}} & 0.0{\scriptsize$\pm$0.0} & 53.5{\scriptsize$\pm$1.9} & 0.0{\scriptsize$\pm$0.0} & 43.0{\scriptsize$\pm$2.0} \\
07 & Blue-Bottle Redox Cycle & TM & \textbf{10.8{\scriptsize$\pm$3.8}} & \textbf{36.6{\scriptsize$\pm$1.4}} & 1.7{\scriptsize$\pm$1.4} & 24.6{\scriptsize$\pm$1.1} & 0.0{\scriptsize$\pm$0.0} & 4.5{\scriptsize$\pm$0.4} \\
08 & Centrifuge Tube Unloading & IO & \textbf{30.8{\scriptsize$\pm$6.3}} & \textbf{77.8{\scriptsize$\pm$2.2}} & 6.7{\scriptsize$\pm$3.8} & 65.5{\scriptsize$\pm$1.1} & 10.8{\scriptsize$\pm$5.8} & 72.8{\scriptsize$\pm$4.9} \\
09 & Centrifuge Tube Loading & IO & 15.0{\scriptsize$\pm$4.3} & 73.3{\scriptsize$\pm$2.9} & \textbf{29.2{\scriptsize$\pm$7.2}} & \textbf{77.4{\scriptsize$\pm$2.7}} & 11.7{\scriptsize$\pm$7.6} & 66.4{\scriptsize$\pm$4.0} \\
10 & Oven Loading \& Temp.\ Set. & IO & 33.3{\scriptsize$\pm$12.6} & 86.1{\scriptsize$\pm$3.0} & 15.8{\scriptsize$\pm$8.0} & 80.0{\scriptsize$\pm$1.5} & \textbf{55.0{\scriptsize$\pm$13.0}} & \textbf{89.9{\scriptsize$\pm$1.8}} \\
11 & Oven Unloading & IO & \textbf{89.2{\scriptsize$\pm$3.8}} & \textbf{96.9{\scriptsize$\pm$1.4}} & 50.0{\scriptsize$\pm$6.6} & 81.5{\scriptsize$\pm$2.3} & 54.2{\scriptsize$\pm$13.8} & 72.8{\scriptsize$\pm$8.7} \\
12 & Whole-Sample Solid Weighing & MD & \textbf{35.0{\scriptsize$\pm$15.0}} & \textbf{45.1{\scriptsize$\pm$11.0}} & 28.3{\scriptsize$\pm$8.0} & 37.5{\scriptsize$\pm$7.8} & 34.2{\scriptsize$\pm$8.8} & 44.9{\scriptsize$\pm$7.4} \\
13 & Color-Endpoint Titration & MD & \textbf{30.0{\scriptsize$\pm$2.5}} & \textbf{49.7{\scriptsize$\pm$1.3}} & 1.7{\scriptsize$\pm$2.9} & 25.2{\scriptsize$\pm$2.0} & 28.3{\scriptsize$\pm$12.3} & 45.2{\scriptsize$\pm$9.6} \\
14 & Target-Mass Powder Weighing & MD & \textbf{1.7{\scriptsize$\pm$2.9}} & 18.0{\scriptsize$\pm$1.9} & 0.8{\scriptsize$\pm$1.4} & \textbf{37.2{\scriptsize$\pm$4.7}} & 0.0{\scriptsize$\pm$0.0} & 29.0{\scriptsize$\pm$1.5} \\
\midrule
& \textit{Average (14 demonstrated tasks)} & All & \textbf{34.2{\scriptsize$\pm$0.4}} & \textbf{60.7{\scriptsize$\pm$0.5}} & 23.4{\scriptsize$\pm$0.5} & 55.9{\scriptsize$\pm$0.9} & 25.2{\scriptsize$\pm$1.6} & 51.1{\scriptsize$\pm$0.1} \\
\bottomrule
\end{tabular*}
\end{table}

\section{Task Details and Evaluation Rubrics}
\label{app:tasks}

\begin{figure}[p]
\centering
\includegraphics[page=1,width=\textwidth,height=0.88\textheight,keepaspectratio]{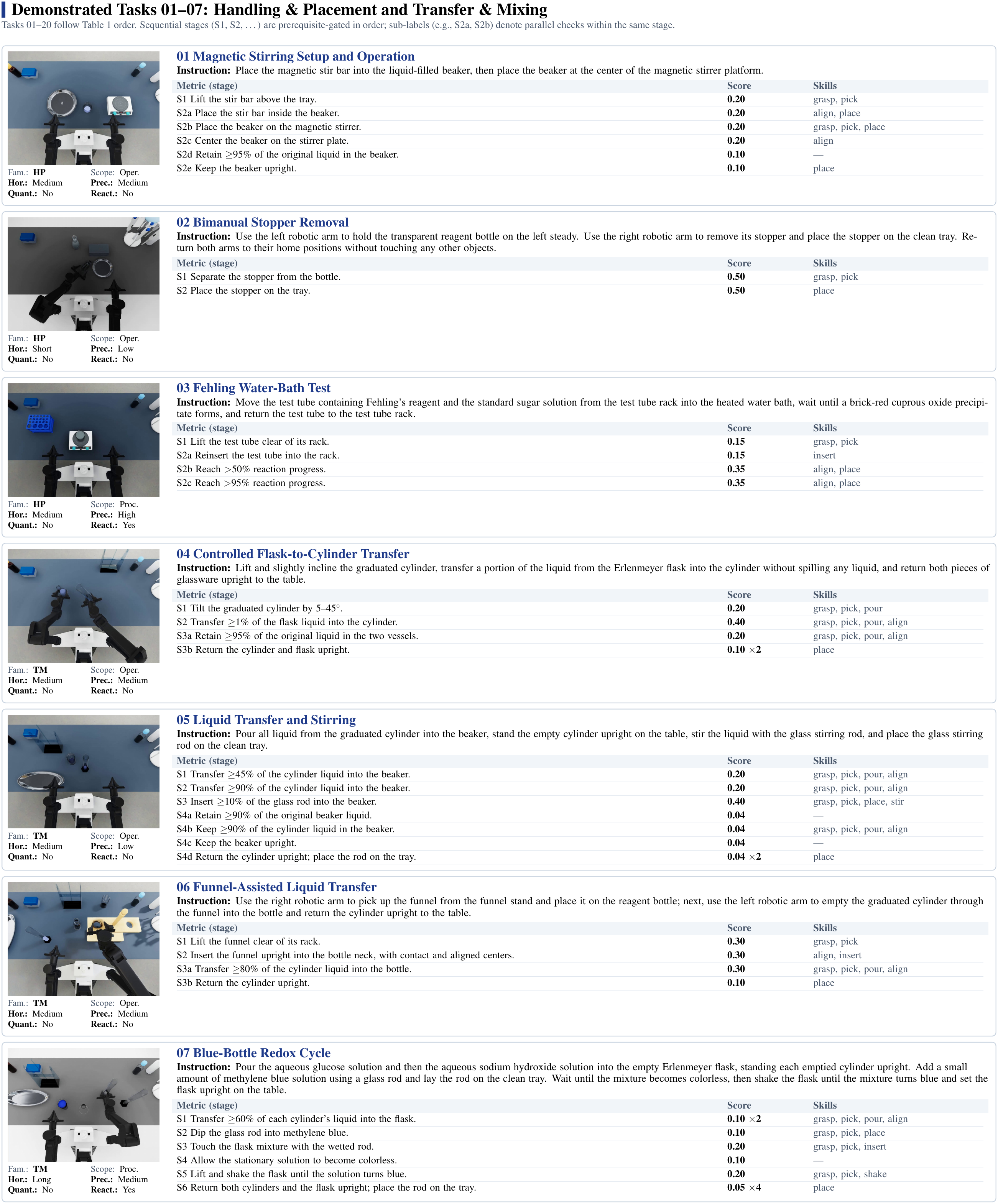}
\caption{Demonstrated tasks 01--07 (Handling \& Placement and
Transfer \& Mixing): scenes, canonical instructions, capability annotations, and
stage-wise evaluation rubrics. Stages S1, S2, \ldots\ are graded in order; lettered sub-labels (e.g., S2a, S2b) are checked in parallel within the same stage.}
\label{fig:app_tasks_p1}
\end{figure}

\begin{figure}[p]
\centering
\includegraphics[width=\textwidth,height=0.88\textheight,keepaspectratio]{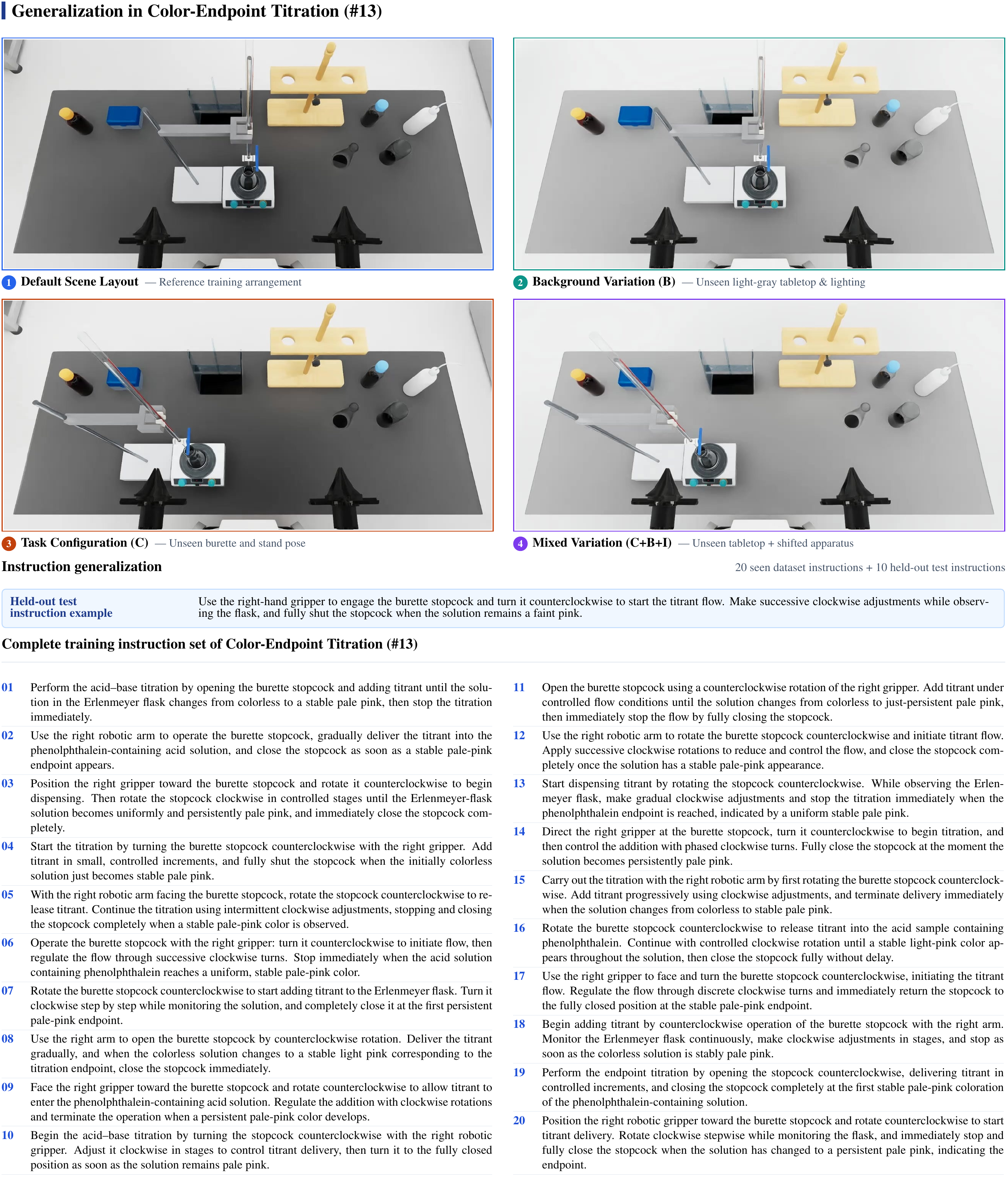}
\caption{Within-task generalization settings for Color-Endpoint Titration (\texttt{\#13}).
Top: default training layout alongside background (B), task-configuration (C), and mixed (C+B+I) test variations.
Bottom: a held-out test instruction and the complete set of 20 training instructions.}
\label{fig:app_gen_titration}
\end{figure}

Figures~\ref{fig:app_tasks_p1}--\ref{fig:app_tasks_zeroshot} document
all 20 tasks in the order of Table~\ref{tab:procedures}, each with a
representative scene, its instruction, capability annotations, and
stage-wise rubric (metrics S1, S2, \ldots\ with score weights summing to 1
and associated atomic skills; ``$\times N$'' marks $N$ independently
scored instances). Stages S1, S2, \ldots\ are graded in order, while lettered sub-labels (e.g., S1a, S1b or S2a, S2b) are checked in parallel within the same stage.
Figure~\ref{fig:app_gen_titration} further illustrates the controlled within-task
variations of Section~\ref{sec:generalization_protocol} on
Color-Endpoint Titration (\texttt{\#13}), including the complete set of 20 training instructions used for nstruction variation. Complementing the family-level summary in Table~\ref{tab:main_results}, Table~\ref{tab:app_demo_full} reports the complete per-task success rates and stage scores across all 14 demonstrated tasks.

\begin{figure}[p]
\centering
\includegraphics[page=2,width=\textwidth,height=0.88\textheight,keepaspectratio]{fig/wetlab_all20_tasks_editable.pdf}
\caption{Demonstrated tasks 08--14 (Instrument Operation and
Measurement \& Dosing): scenes, canonical instructions, capability annotations, and
stage-wise evaluation rubrics. Stages S1, S2, \ldots\ are graded in order; lettered sub-labels (e.g., S2a, S2b) are checked in parallel within the same stage.}
\label{fig:app_tasks_p2}
\end{figure}

\begin{figure}[p]
\centering
\includegraphics[page=3,width=\textwidth,height=0.88\textheight,keepaspectratio]{fig/wetlab_all20_tasks_editable.pdf}
\caption{Zero-shot tasks 15--20, which have no task-specific
demonstrations: scenes, canonical instructions, capability annotations, and
stage-wise evaluation rubrics. Stages S1, S2, \ldots\ are graded in order; lettered sub-labels (e.g., S2a, S2b) are checked in parallel within the same stage.}
\label{fig:app_tasks_zeroshot}
\end{figure}

\end{document}